\documentclass[lettersize,journal]{IEEEtran}
\usepackage{amsmath,amsfonts}
\usepackage{algorithmic}
\usepackage{algorithm}
\usepackage{array}
\usepackage[caption=false,font=normalsize,labelfont=sf,textfont=sf]{subfig}
\usepackage{textcomp}
\usepackage{stfloats}
\usepackage{url}
\usepackage{verbatim}
\usepackage{graphicx}
\usepackage{orcidlink}
\usepackage{color}
\usepackage{cite}
\usepackage[switch]{lineno}
\usepackage{kotex}
\usepackage{booktabs}
\usepackage{amsmath}
\usepackage{subfig}
\usepackage{multirow}
\usepackage[normalem]{ulem} 
\usepackage{fbox}
\usepackage{multirow}
\usepackage{caption}
\usepackage{tabularray}
\usepackage{array}
\usepackage{graphicx}
\usepackage{adjustbox}
\usepackage{mwe}
\usepackage{graphbox}
\usepackage{amsmath}
\usepackage{orcidlink}

\begin{document}
\title{Splat2View: Learning Viewpoint Utility Fields \\for 3D Gaussian Splatting}

\author{
Kyumin Kim\orcidlink{0009-0003-9808-9022},
Dohae Lee\orcidlink{0000-0003-4593-6614},
Hanul Baek\orcidlink{0009-0006-8154-1969},
Minseok Lee\orcidlink{0009-0009-5947-0203},
Ho Jung Lee\orcidlink{0009-0008-3122-8493},
Hayeon Kim\orcidlink{0000-0002-6529-0921},
and In-Kwon Lee\orcidlink{0000-0002-1534-1882}

\thanks{Manuscript received XXX XXX, XXX.}
\thanks{This work was supported by the National Research Foundation of Korea (NRF) and the Institute of Information \& Communications Technology Planning \& Evaluation (IITP) grants funded by the Korea government (MSIT) (Nos. RS-2024-00348094 and RS-2026-25528103), and by the Starting Growth Technological R\&D Program (TIPS Program) funded by the Ministry of SMEs and Startups (MSS, Korea) (No. RS-2024-00553521).}
\thanks{Kyumin Kim and In-Kwon Lee are with Dept. of Intelligence Convergence, Yonsei University, Seoul 03722, South Korea. [e-mail: {kkm8121, iklee}@yonsei.ac.kr].}
\thanks{Dohae Lee and In-Kwon Lee are with MeTown Inc., Gyeonggi-do 15588, South Korea. [e-mail: dohaelee@metown.ai, iklee@metown.co.kr]}
\thanks{Dohae Lee, Hanul Baek, Minseok Lee, Ho Jung Lee and In-Kwon Lee are with Dept. of Computer Science, Yonsei University, Seoul 03722, South Korea. [e-mail: {dohalee, bbhn2024, lms7127, dearshawn, iklee}@yonsei.ac.kr].}
\thanks{Hayeon Kim is with Dept. of Art \& Technology, Sogang University, Seoul 04107, South Korea. [e-mail: {qoocrab@sogang.ac.kr}.]}
\thanks{Corresponding author: In-Kwon Lee}
}


\markboth{IEEE TRANSACTIONS ON VISUALIZATION AND COMPUTER GRAPHICS,~Vol.~XX, No.~XX, XXX~XXX}%
{Splat2View: Learning Viewpoint Utility Fields for 3D Gaussian Splatting}



\maketitle

\begin{abstract}
We propose Splat2View, which models viewpoint utility in a reconstructed 3D Gaussian Splatting (3DGS) scene as a continuous Viewpoint Utility Field (VUF). VUF combines view-dependent rendering reliability and object representativeness, extending 3DGS into a viewability-aware representation. Given an optimized 3DGS and a target specification, Splat2View infers the VUF in a feed-forward manner without requiring the training images or camera poses used for reconstruction. TraceNet predicts training-time observation traces from optimized Gaussian attributes to estimate rendering reliability, while IconNet distills the viewpoint preference of a vision--language model into a directional Gaussian representation to estimate object representativeness. Once constructed, the VUF can be queried efficiently across viewpoints without repeated RGB rendering or image-based model evaluation. Across our evaluation benchmarks, Splat2View achieves a better balance between rendering quality and object representativeness than geometric and image-based methods for optimal view selection, while maintaining competitive visual quality with substantially lower memory cost than image-based methods for camera trajectory generation. Human evaluation further shows strong agreement between VUF-selected viewpoints and user preferences. These results demonstrate that the VUF effectively models viewpoint utility by integrating rendering reliability and object representativeness, and can serve as a reusable viewpoint representation for diverse camera optimization problems.
\end{abstract}


\section{Introduction}

\IEEEPARstart{3}D Gaussian Splatting (3DGS)~\cite{kerbl2023gaussians} provides high-quality novel-view synthesis and real-time rendering, making it an effective 3D scene representation for a wide range of downstream applications. However, a reconstructed 3DGS alone does not indicate how useful each viewpoint is for observing the scene and its objects. Not all viewpoints are equally useful: some may render reliably but fail to reveal the identity or distinctive features of a target object, while others may show the object representatively yet suffer from reconstruction errors such as blur or artifacts. Therefore, evaluating a good viewpoint requires considering both rendering reliability and object representativeness. To this end, we construct a Viewpoint Utility Field (VUF) that continuously represents and queries such viewpoint-dependent utility over the viewing space.

Estimating such viewpoint utility is particularly challenging when reconstruction-time information is no longer available for a reconstructed 3DGS asset. After reconstruction, a 3DGS can be exported as a standalone 3D asset and reused in viewers, web applications, or graphics pipelines, where downstream users may no longer have access to reconstruction-time information such as the original training images or camera poses~\cite{kim2026rotgs, jung2025clothingtwin, baek20263d}. A common way to directly evaluate viewpoint quality is to render RGB images from multiple camera poses and assess each result using image-based models such as image quality assessment (IQA) networks or vision-language models (VLMs)~\cite{yang2022maniqa,tschannen2025siglip2}. However, this requires repeated RGB rendering and network inference for every candidate viewpoint, causing computation and memory costs to accumulate as the number of evaluated viewpoints increases. This becomes a direct bottleneck in tasks such as optimal view selection and camera trajectory optimization, which require repeated evaluation of many viewpoints. Therefore, a representation is needed that infers viewpoint utility from an optimized 3DGS without reconstruction-time information and can be efficiently queried across diverse viewpoints.

Previous studies on viewpoint selection and camera planning have explored a wide range of criteria for defining good viewpoints, from geometric measures such as projected area, visibility, and entropy to semantic readability, perceptual preference, and photographic composition~\cite{bordoloi2005view,takahashi2005feature,mortara2009semantics,secord2011perceptual,wei2018goodview,hong2021composing}. In 3DGS, several methods have also been proposed to evaluate viewpoints using geometry or camera coverage~\cite{liu2024splatraj,wilson2025popgs,chen2026converge,li2026ougs}, while image-based approaches can directly assess visual or semantic quality by applying IQA or semantic models to rendered images~\cite{yang2022maniqa,tschannen2025siglip2}. However, these approaches mainly focus on designing scoring functions or optimizers for specific camera tasks, or rely on observation information available during reconstruction~\cite{liu2024splatraj,tang2026aesthetic,chen2026converge}. In addition, image-based evaluation requires RGB rendering and model inference whenever a new viewpoint is evaluated. In contrast, rather than designing a task-specific scoring function for a particular camera optimization problem, we model viewpoint utility directly from the reconstructed 3DGS as a 3D field that can be shared across diverse downstream tasks.

To this end, we propose Splat2View, which infers a Viewpoint Utility Field from a reconstructed 3DGS for a specified target. Splat2View decomposes viewpoint utility into two complementary components: view-dependent rendering reliability and object representativeness. TraceNet is motivated by the observation that the rendering reliability of 3DGS is closely related to how sufficiently each Gaussian was observed during reconstruction and from which directions it was observed. It feed-forwardly infers training-time observation traces encoded in the geometry and appearance of optimized Gaussians, and uses them to estimate rendering reliability at arbitrary viewpoints. In parallel, IconNet leverages the visual prior of VLMs trained on large-scale image--text data, which captures typical and easily recognizable viewpoints of objects~\cite{tschannen2025siglip2,majumder2025which}. It distills the viewpoint preference of a VLM into a directional Gaussian representation, enabling object representativeness to be estimated at novel viewpoints without repeatedly running the VLM. Finally, we combine the two fields to construct a VUF that assigns high utility to viewpoints that are both reliable to render and representative.

We evaluate Splat2View from two perspectives: its network components and downstream camera optimization tasks. Experimental results show that TraceNet and IconNet effectively estimate view-dependent rendering reliability and object representativeness, respectively, while the VUF combining the two achieves a better balance between rendering quality and object representativeness in optimal view selection than existing methods. Human evaluation further shows that VUF-selected viewpoints are highly aligned with user-preferred viewpoints. Applying the same VUF to camera trajectory generation also maintains competitive visual quality while achieving lower memory cost and competitive computation cost compared with image-based evaluation. These results demonstrate that modeling rendering reliability and object representativeness as a unified viewpoint utility provides an effective common objective for different camera optimization problems. We further analyze the robustness of TraceNet across reconstruction conditions and under an indoor-to-outdoor domain shift, with additional results provided in the Appendix.

The main contributions of our work are as follows:
\begin{itemize}
    \item We introduce a Viewpoint Utility Field (VUF) that jointly models view-dependent rendering reliability and object representativeness from reconstructed 3DGS.
    
    \item We propose TraceNet, which infers training-time observation magnitude and direction from optimized Gaussian attributes, and IconNet, which distills VLM viewpoint preferences into per-Gaussian directional representations.
    
    \item We demonstrate that VUF can be applied to multiple downstream camera optimization tasks, achieving strong view quality, lower memory cost than image-based methods, and high agreement with human preferences.
\end{itemize}

\section{Related Work}
\subsection{Viewpoint Selection and Camera Planning}

Selecting viewpoints that effectively present 3D objects and scenes has long been studied in visualization and computer graphics. Early work defined informative viewpoints using geometric cues such as projected area, visibility, entropy, and feature coverage~\cite{bordoloi2005view,takahashi2005feature}. Subsequent studies moved beyond geometric coverage toward semantic best views that better reveal object characteristics and meaning~\cite{mortara2009semantics,dutagaci2010benchmark}, as well as perceptual viewpoint preferences and canonical views, reflecting the observation that people tend to perceive certain directions as more natural and representative for specific objects~\cite{secord2011perceptual,mezuman2012canonical}. These ideas have also been extended to virtual cinematography, leading to camera placement and trajectory planning methods that consider object layout, framing constraints, and photographic composition~\cite{bares2000virtual,zhang2023sceneviewer,zhang2024scenephotographer}.

Recently, such viewpoint reasoning has also been explored through view-dependent fields in neural scene representations. 
Aesthetic Camera Viewpoint Suggestion constructs an aesthetic field from captured scene observations to predict visually appealing viewpoints of a real scene~\cite{tang2026aesthetic}. 
This line of work focuses on modeling photographic aesthetics from additional image observations. 
In our setting, the goal is to characterize viewpoint-dependent properties of a reconstructed 3DGS, including rendering reliability and target object representativeness.
VUF is therefore constructed directly from the optimized 3DGS and can be queried without access to additional ground-truth scene images.

This distinction is particularly important for 3DGS, whose reconstruction quality can vary substantially across viewpoints due to limited training observations, producing blur, holes, or other artifacts~\cite{wilson2025popgs,li2026ougs}. 
Existing viewpoint reasoning approaches generally do not explicitly characterize such reconstruction-dependent reliability. 
We therefore model rendering reliability together with object representativeness, so that viewpoint utility reflects both the quality of the reconstructed observation and how effectively the target object is presented.

\begin{figure*}[ht!]
    \centering
    \includegraphics[width=\textwidth]{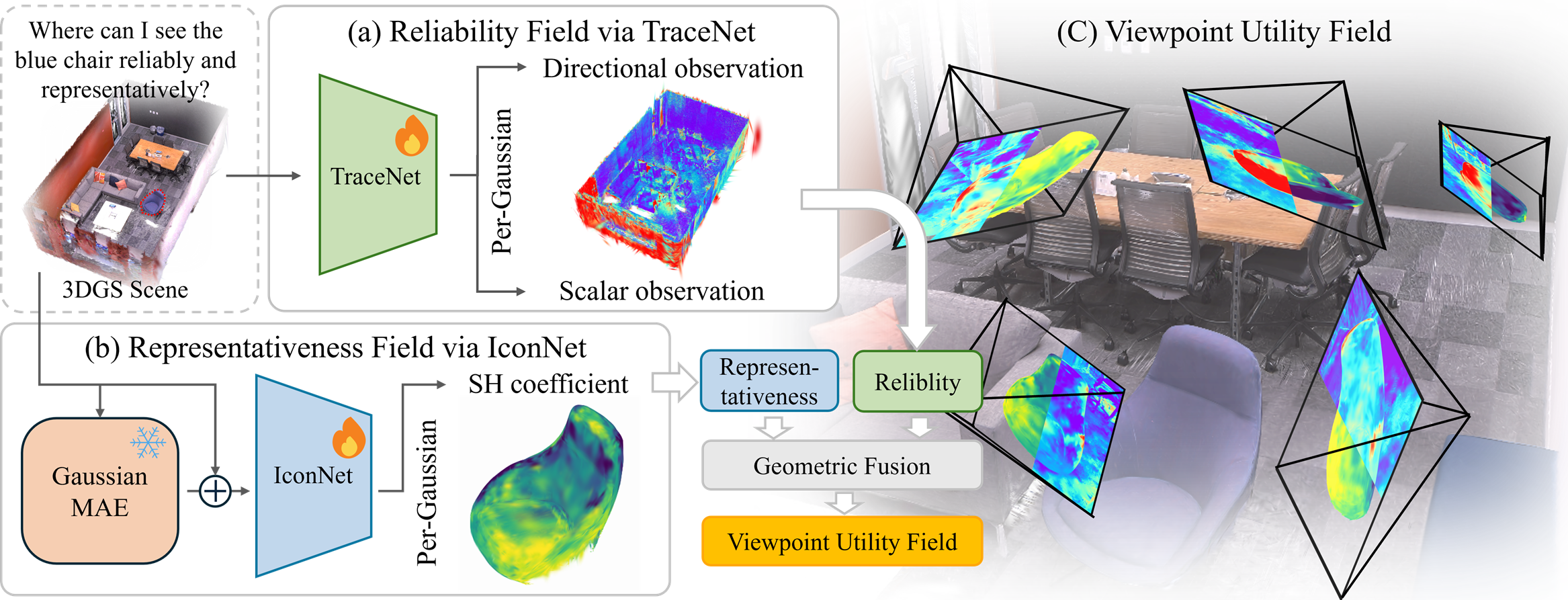}
    \caption{
Overview of Splat2View. Given a reconstructed 3DGS scene and a specified
target, (a) TraceNet predicts per-Gaussian observation traces, consisting
of observation magnitude and directional observation distribution, to
construct a scene-level view-dependent reliability field.
(b) IconNet predicts directional representativeness for the target
Gaussians, encoded by spherical harmonics (SH) coefficients using Gaussian
attributes and pretrained shape features, to construct an object
representativeness field.
(c) The two complementary fields are geometrically fused into the
Viewpoint Utility Field (VUF), which assigns high utility to viewpoints
that are both reliable and representative.
}
    \label{fig:overview}
\end{figure*}

\subsection{View-dependent Reliability}

Neural scene representations such as NeRF~\cite{mildenhall2021nerf} and 3DGS reconstruct scenes from limited training observations, and therefore their reconstruction quality and uncertainty can vary across novel viewpoints. To address this issue, prior work has explored uncertainty estimation for radiance fields, as well as active view selection and next-best-view methods that select informative new observations to improve the current reconstruction~\cite{goli2024bayesrays,jiang2024fisherrf,wilson2025popgs,li2026ougs}. FisherRF measures the expected information gain of candidate views using Fisher information over radiance-field parameters and selects the next view that is most useful for reconstruction~\cite{jiang2024fisherrf}. In 3DGS, methods such as POp-GS and OUGS have also been proposed to evaluate reconstruction uncertainty using Gaussian parameter uncertainty and select new observations accordingly~\cite{wilson2025popgs,li2026ougs}. More recently, approaches have used training camera coverage to measure how sufficiently specific Gaussians or spatial regions have been observed and incorporate this information into camera selection~\cite{chen2026converge, xue2026uncertainty}.

These methods generally assume access to the training observations or reconstruction process, and focus on constructing uncertainty or coverage representations or selecting the next observation to improve reconstruction~\cite{jiang2024fisherrf,wilson2025popgs,li2026ougs,chen2026converge}. In contrast, TraceNet introduces no additional uncertainty parameters during reconstruction. Instead, it feed-forwardly infers training-time observation magnitude and direction from structural cues encoded in the geometry and appearance of already optimized Gaussians. This enables view-dependent rendering reliability to be estimated even for standalone reconstructed 3DGS assets without access to the original training images or camera poses.

\subsection{View-dependent Representativeness}

A good viewpoint is not only one that reveals a large amount of geometry, but also one that presents an object representatively so that its key characteristics can be easily recognized by humans~\cite{mortara2009semantics,secord2011perceptual}. Classical perceptual studies have analyzed canonical-view preferences, where certain viewing directions are perceived as more natural and representative than others for a given object~\cite{secord2011perceptual,mezuman2012canonical}. Mezuman and Weiss exploit the close relationship between viewpoint distributions in Internet images and human-preferred canonical views to learn canonical object viewpoints from large-scale web image collections~\cite{mezuman2012canonical}. This suggests that large-scale collections of human-captured and human-selected images contain a statistical visual prior about which viewing directions provide natural representations of objects~\cite{mezuman2012canonical}.

Meanwhile, image-based approaches have studied good viewpoints by directly learning human preferences for framing and composition~\cite{wei2018goodview,hong2021composing,zhang2021composition}. Good View Hunting learns relative human preferences for photographic composition from dense view pairs of the same scene~\cite{wei2018goodview}. Hong et al.~\cite{hong2021composing} learn photographic composition for automatic image recomposition, while Zhang et al.~\cite{zhang2021composition} assess image composition and visual quality from data. More recently, language supervision has also been incorporated into viewpoint evaluation~\cite{majumder2025which}.

These image-based approaches have the advantage of directly capturing aspects of viewpoint quality that are difficult to define using geometric criteria alone, such as human preference, composition, and semantics~\cite{wei2018goodview,hong2021composing,majumder2025which}. However, evaluating a novel viewpoint in a 3D scene typically requires rendering an RGB image at each camera pose and repeatedly running a 2D model. Instead of repeatedly evaluating such image-space priors, IconNet in Splat2View uses the viewpoint preference of a VLM trained on large-scale image--text data as supervision and distills it into a view-dependent directional representation of Gaussians~\cite{tschannen2025siglip2,majumder2025which}. This enables object representativeness to be inferred in the 3DGS at inference time without repeated VLM evaluation on candidate RGB images.

\section{Method}
\subsection{Problem Formulation}
Our goal is to construct a Viewpoint Utility Field (VUF) from a trained 3D Gaussian Splatting (3DGS)~\cite{kerbl2023gaussians} scene for a specified target, where the field represents how useful it is to observe the scene from an arbitrary viewpoint. An overview of Splat2View is shown in Figure~\ref{fig:overview}. We define a trained 3DGS scene as $\mathcal{G} = \{g_i\}_{i=1}^{N}$, where each Gaussian $g_i$ consists of a position $\mu_i$, rotation $r_i$, scale $s_i$, opacity $o_i$, and spherical harmonic coefficients $sh_i$ representing appearance. For viewpoint utility, let
$\mathcal{G}_t \subseteq \mathcal{G}$ denote the Gaussian subset
corresponding to the specified target. Splat2View operates on the trained 3DGS with a specified target and does not require reconstruction-time information during inference. Let $\mathcal{V}$ denote the space of valid camera viewpoints, and let $v \in \mathcal{V}$ be an arbitrary viewpoint. We construct a function $U_{\mathcal{G}_t}$ that assigns a scalar value indicating how useful each viewpoint is for observing the 3DGS:

\begin{equation}
U_{\mathcal{G}_{t}}: \mathcal{V} \rightarrow \mathbb{R}_{\geq 0}.
\end{equation}
We define $U_{\mathcal{G}_t}$ as the Viewpoint Utility Field (VUF),
which continuously represents viewpoint-dependent utility for a specified
target in a 3DGS. The VUF combines view-dependent reliability and object representativeness. To model these two complementary
aspects of viewpoint utility, we decompose it into view-dependent
reliability $R_{\mathcal{G}}(v)$ and view-dependent representativeness
$P_{\mathcal{G}_t}(v)$. By constructing these view-dependent utilities over the reconstructed
3DGS, Splat2View extends 3DGS from a representation for rendering scene
appearance into a viewability-aware representation that also indicates
where the scene is useful to observe.

\subsection{Reliability Field via TraceNet}

We propose TraceNet to estimate the rendering reliability $R_{\mathcal{G}}(v)$ at an arbitrary viewpoint $v$ from an optimized 3DGS. TraceNet infers the training-time observation trace encoded in each Gaussian and queries it according to the viewing direction to construct a view-dependent reliability field.

\subsubsection{Observation Traces in Optimized Gaussians}
Since 3DGS optimizes Gaussian geometry and appearance based on the given training views, the optimized Gaussian attributes implicitly retain structural differences that reflect how each Gaussian was observed during training. This observation history is closely related to novel-view rendering reliability. Gaussians that are sufficiently observed are more likely to be optimized stably, whereas Gaussians with sparse observations or strong directional bias are more likely to produce reconstruction errors at unseen viewpoints. We therefore infer the training-time observation of each Gaussian and use it as an observation trace for estimating view-dependent reliability.

The observation trace consists of two components: an observation magnitude $a_i$ and a directional observation distribution $p_i$. The observation magnitude $a_i$ represents how sufficiently Gaussian $g_i$ was observed during training. However, because the stability of novel-view rendering can vary depending on the directions from which the same Gaussian was observed, observation magnitude alone is insufficient to represent view-dependent reliability. To capture directional information, we uniformly define $B$ directional bins on a unit sphere centered at each Gaussian and represent the directional observation of Gaussian $g_i$ as $p_i = [p_{i,1}, \ldots, p_{i,B}]$. Here $p_{i,k}$ denotes the relative amount by which $g_i$ was observed from the $k$-th direction, normalized such that $\sum_{k=1}^{B} p_{i,k}=1$. Together, $a_i$ and $p_i$ describe both ``how sufficiently the Gaussian was observed'' and ``from which directions it was observed.''

To train TraceNet, we generate per-Gaussian pseudo ground truth $a_i$ and $p_i$ using the camera poses provided in the training dataset. For each training view, we measure the contribution of a Gaussian to image formation as an observation signal and accumulate it across multiple training views to construct the observation magnitude. At the same time, each observation is accumulated into the corresponding directional bin according to the viewing direction from the Gaussian toward the camera, forming the directional observation distribution. Further details are provided in the Appendix.

\subsubsection{TraceNet}

TraceNet infers the observation traces defined above from the Gaussian attributes of an optimized 3DGS. For each Gaussian $g_i$, it takes the position, rotation, scale, opacity, and DC color as input, and uses Point Transformer V3 (PTv3)~\cite{wu2024ptv3} as the backbone to capture spatial context among Gaussians. TraceNet jointly predicts the observation magnitude $\hat{a}_i$ and directional observation distribution $\hat{p}_i$ for each Gaussian:

\begin{equation}
T_{\theta}(\mathcal{G})
=
\{(\hat{a}_i,\hat{p}_i)\}_{i=1}^{N},
\end{equation}
where $T{\theta}$ denotes TraceNet parameterized by $\theta$, $\hat{a}_i$ denotes the predicted observation magnitude of Gaussian $g_i$, and $\hat{p}_i=[\hat{p}_{i,1},\ldots,\hat{p}_{i,B}]$ denotes the predicted directional observation distribution. TraceNet is trained with three loss terms to jointly reconstruct the observation magnitude and directional observation. First, we use the following $L_1$ loss to reconstruct the observation magnitude:
\begin{equation}
\mathcal{L}_{\mathrm{mag}}
=
\frac{1}{N}
\sum_{i=1}^{N}
|\hat{a}_i-a_i|.
\end{equation}
Directional observations are not independent classes, but instead exhibit spatial relationships on the unit sphere. Therefore, we use a spherical optimal transport loss to account for the angular relationships between neighboring directional bins:
\begin{equation}
\mathcal{L}_{\mathrm{dir}}
=
\frac{1}{N}
\sum_{i=1}^{N}
\mathrm{OT}(\hat{p}_i,p_i).
\end{equation}
In addition, we use a bin-wise observation loss to reconstruct not only the shape of the directional distribution but also the observation magnitude in each direction:
\begin{equation}
\mathcal{L}_{\mathrm{bin}}
=
\frac{1}{N}
\sum_{i=1}^{N}
\|\hat{a}_i\hat{p}_i-a_ip_i\|_1.
\end{equation}
The final training objective is defined as the weighted sum of the three loss terms:
$
\mathcal{L}_{\mathrm{Trace}}
=
\lambda_{\mathrm{mag}}\mathcal{L}_{\mathrm{mag}}
+
\lambda_{\mathrm{dir}}\mathcal{L}_{\mathrm{dir}}
+
\lambda_{\mathrm{bin}}\mathcal{L}_{\mathrm{bin}},
$
where $\lambda_{\mathrm{mag}}$, $\lambda_{\mathrm{dir}}$, and $\lambda_{\mathrm{bin}}$ control the relative weights of the corresponding loss terms.

\subsubsection{View-dependent Reliability Estimation} 
Using the observation traces predicted by TraceNet, we compute the reliability of each Gaussian at an arbitrary viewpoint $v$. Let $c_v$ denote the camera center of viewpoint $v$. The unit direction vector from Gaussian $g_i$ toward the camera is defined as: $d_{i,v}
=
\frac{c_v-\mu_i}
{\|c_v-\mu_i\|}.
$
Let $\{b_k\}_{k=1}^{B}$ denote the unit vectors corresponding to the $B$ directional bins defined above. To measure how well the current viewing direction $d_{i,v}$ aligns with each directional bin, we define the angular weight as:

\begin{equation}
\omega_{i,v,k}
=
\max(0,d_{i,v}^{\top}b_k).
\label{eq:1}
\end{equation}

We combine this with the observation magnitude and directional observation distribution predicted by TraceNet to compute the reliability of Gaussian $g_i$ at viewpoint $v$:
\begin{equation}
\rho_i(v)
=
\hat{a}_i
\sum_{k=1}^{B}
\omega_{i,v,k}\hat{p}_{i,k}.
\end{equation}
Thus, $\rho_i(v)$ takes a higher value when Gaussian $g_i$ was sufficiently observed during training and was predominantly observed from directions similar to the current viewpoint. After computing the view-dependent reliability $\rho_i(v)$ for each Gaussian, we aggregate these values into a view-level reliability score. Specifically, we compute a reliability map for viewpoint $v$ by alpha blending $\rho_i(v)$ as the Gaussian attribute in place of color using the standard 3DGS rasterizer~\cite{kerbl2023gaussians}. The final reliability $R_{\mathcal{G}}(v)$ is computed as the mean value of the resulting reliability map.

\subsection{Representativeness Field via IconNet}
We propose IconNet, which models how representatively the object is observed as a function of viewing direction through the view-dependent representativeness $P_{\mathcal{G}_t}(v)$. IconNet distills viewpoint preferences obtained from a VLM~\cite{tschannen2025siglip2} into directional Gaussian representations, thereby constructing a Gaussian-level representativeness field for the object.

\subsubsection{Representativeness Prior from Vision--Language Models}
Representativeness is difficult to define explicitly using simple geometric criteria alone. VLMs trained on large-scale image--text pairs encode visual priors about the typical appearance and viewing directions of objects, and viewpoints that better reveal distinctive object characteristics and facilitate recognition tend to exhibit higher image--text alignment with text describing the object~\cite{mezuman2012canonical}. We exploit this property by using the VLM score as a teacher signal that provides relative preferences among multiple viewpoints of the same object. Specifically, we sample $M$ viewpoints $\{v_m\}_{m=1}^{M}$ around the object and render an RGB image $I_m$ from each viewpoint. The representativeness teacher signal $y_m$ for each sampled viewpoint is then obtained by computing the similarity between the rendered image and a text prompt describing the object using the VLM.

\subsubsection{IconNet}

IconNet infers directional representativeness from the Gaussian attributes and pretrained 3D shape features. Similar to
TraceNet, it takes the attributes of each target Gaussian
$g_i \in \mathcal{G}_t$ as input and additionally incorporates a shape
feature extracted using GaussianMAE~\cite{ma2025shapesplat}. 
Specifically, the Gaussian attributes and shape feature of $g_i$ are
independently projected through linear layers and concatenated to form
the input feature $z_i$, and the target input feature set is defined as
$\mathcal{Z}_t=\{z_i \mid g_i \in \mathcal{G}_t\}$. The resulting
features $\mathcal{Z}_t$ are then fed into a PTv3 backbone, and IconNet
predicts degree-2 spherical harmonics (SH) coefficients
$h_i \in \mathbb{R}^{9}$ for each target Gaussian to represent
view-dependent representativeness:
\begin{equation}
I_{\phi}(\mathcal{Z}_t)
=
\{h_i \mid g_i \in \mathcal{G}_t\},
\end{equation}
where $I_{\phi}$ denotes IconNet parameterized by $\phi$ and $\mathbf{h}_i$ denotes the representativeness SH coefficients of Gaussian $g_i$. IconNet computes the representativeness of each training viewpoint from $h_i$ and is trained to align it with the VLM teacher score. Specifically, we first use a regression loss between the predicted representativeness $\hat{P}_{\mathcal{G}_t}(v_m)$ at viewpoint $v_m$ and the teacher score $y_m$:

\begin{equation}
\mathcal{L}_{\mathrm{reg}}
=
\frac{1}{M}
\sum_{m=1}^{M}
\left(
\hat{P}_{\mathcal{G}_t}(v_m)-y_m
\right)^2.
\end{equation}
In addition, we use a pairwise ranking loss to preserve the relative representativeness ordering among viewpoints. For a pair of viewpoints whose teacher scores satisfy $y_i > y_j$:

\begin{equation}
\mathcal{L}_{\mathrm{rank}}
=
\max\left(
0,\,
m-\hat{P}_{\mathcal{G}_t}(v_i)+\hat{P}_{\mathcal{G}_t}(v_j)
\right),
\end{equation}
where $m$ denotes the ranking margin. The training objective is defined as:
$
\mathcal{L}_{\mathrm{Icon}}
=
\lambda_{\mathrm{reg}}\mathcal{L}_{\mathrm{reg}}
+
\lambda_{\mathrm{rank}}\mathcal{L}_{\mathrm{rank}}.
$
$\lambda_{\mathrm{reg}}$ and $\lambda_{\mathrm{rank}}$ control the relative weights of the corresponding loss terms.

\subsubsection{View-dependent Representativeness Estimation}
Using the per-Gaussian SH coefficients predicted by IconNet, we compute
the view-dependent representativeness of each target Gaussian at an
arbitrary viewpoint $v$. The representativeness of Gaussian
$g_i \in \mathcal{G}_t$ is defined as:
\begin{equation}
q_i(v)
=
\sigma
\left(
Y(d_{i,v})^{\top}h_i
\right),
\end{equation}
where $d_{i,v}$ denotes the viewing direction from Gaussian $g_i$
toward the camera, $\sigma(\cdot)$ denotes the sigmoid function and $Y(d_{i,v})$ is the corresponding SH basis
vector. To compute $P_{\mathcal{G}_t}(v)$, $q_i(v)$ is assigned to
the target Gaussians, while zero values are assigned to the remaining
Gaussians. These values are alpha blended using the standard 3DGS
rasterizer~\cite{kerbl2023gaussians}. Because the geometry and opacity of all
Gaussians are preserved during rasterization, occlusion by non-target
Gaussians is naturally retained.

\subsection{Viewpoint Utility Field}

We define the Viewpoint Utility Field (VUF) by combining the view-dependent reliability and representativeness constructed above. Reliability indicates how reliably the 3DGS can be observed, whereas representativeness reflects how well the characteristics of the object are revealed. These two components are therefore complementary, and neither alone is sufficient to fully characterize viewpoint utility.

We compute viewpoint utility by directly combining the two component fields using weighted geometric fusion:

\begin{equation}
U_{\mathcal{G}_t}(v)
=
P_{\mathcal{G}_t}(v)^{\lambda}
R_{\mathcal{G}}(v)^{1-\lambda},
\end{equation}
where $\lambda$ controls the relative importance of representativeness and reliability. Geometric fusion favors viewpoints for which both components are high, while reducing the utility when either reliability or representativeness is low. 

For a given scene and target specification, TraceNet and IconNet each
perform a single feed-forward prediction. Thereafter,
$R_{\mathcal{G}}(v)$ and $P_{\mathcal{G}_t}(v)$ can be queried at an
arbitrary viewpoint $v$ and combined to compute
$U_{\mathcal{G}_t}(v)$. Therefore, the constructed VUF is not tied to
a specific viewpoint selection problem and can be commonly used across
diverse downstream tasks, such as optimal viewpoint selection and camera
trajectory generation.

\begin{table*}[t]
\centering
\caption{
Component evaluation of TraceNet and IconNet.
Top-$k\%$ denotes the average PSNR (dB) for reliability and the
normalized GroundingDINO score for representativeness.
Time is reported in ms/view.
Oracle methods are excluded from ranking.
}
\label{tab:component_evaluation}

\resizebox{\textwidth}{!}{
\begin{tabular}{
lcccccc
@{\hspace{3mm}\vrule\hspace{3mm}}
lcccccc
}
\toprule

\multicolumn{7}{c}{\textbf{View-dependent Reliability (TraceNet)}} &
\multicolumn{7}{c}{\textbf{View-dependent Representativeness (IconNet)}} \\

\cmidrule(lr){1-7}
\cmidrule(lr){8-14}

Method
& PLCC$\uparrow$
& SRCC$\uparrow$
& Top-10$\uparrow$
& Top-25$\uparrow$
& Top-50$\uparrow$
& Time$\downarrow$
&
Method
& PLCC$\uparrow$
& SRCC$\uparrow$
& Top-10$\uparrow$
& Top-25$\uparrow$
& Top-50$\uparrow$
& Time$\downarrow$
\\
\midrule

Oracle
& 0.608
& 0.665
& 33.45
& 31.68
& 29.72
& --
&
SigLIP2+MANIQA
& \textbf{0.442}
& \textbf{0.455}
& \textbf{0.815}
& 0.793
& \underline{0.731}
& 54.83
\\

CONVERGE
& \textbf{0.592}
& \textbf{0.594}
& \underline{32.31}
& \textbf{31.03}
& \textbf{29.31}
& 5.09
&
SigLIP2 (Teacher)
& 0.416
& 0.421
& 0.789
& 0.769
& 0.723
& 7.97
\\

Geometric
& 0.232
& 0.189
& 26.30
& 26.40
& 26.36
& 4.68
&
Geometric
& 0.367
& 0.392
& 0.805
& 0.793
& 0.723
& 3.65
\\

Centroid
& 0.335
& 0.327
& 28.40
& 27.98
& 27.64
& 2.46
&
MANIQA
& 0.316
& 0.330
& 0.792
& 0.767
& 0.704
& 46.87
\\

MANIQA
& 0.273
& 0.260
& 28.18
& 27.36
& 27.00
& 54.11
&
SplaTraj
& -0.137
& -0.172
& 0.542
& 0.556
& 0.578
& 2.63
\\

Random
& 0.001
& 0.006
& 25.92
& 25.49
& 25.33
& 0.001
&
Random
& 0.012
& 0.014
& 0.643
& 0.633
& 0.633
& 0.00
\\

\textbf{TraceNet}
& \underline{0.527}
& \underline{0.545}
& \textbf{32.63}
& \underline{30.90}
& \underline{28.84}
& 6.90
&
\textbf{IconNet}
& \underline{0.419}
& \underline{0.439}
& \underline{0.813}
& \textbf{0.796}
& \textbf{0.732}
& \textbf{1.23}
\\

\bottomrule
\end{tabular}
}
\end{table*}

\section{Experiments}
\subsection{Experimental Setup}
\subsubsection{Datasets and Evaluation Protocol}

TraceNet is trained on reconstructed 3DGS assets from multiple datasets provided by SceneSplat++~\cite{ma2025scenesplatpp} to expose the model to diverse scene geometry, capture patterns, and reconstruction characteristics. Specifically, we use 3DGS assets from 3RScan~\cite{wald2019rio}, Aria~\cite{pan2023aria}, ARKitScenes~\cite{baruch2021arkitscenes}, Hypersim~\cite{roberts2021hypersim}, Matterport3D~\cite{chang2017matterport3d}, ScanNet~\cite{dai2017scannet}, and ScanNet++~\cite{yeshwanth2023scannetpp} provided by SceneSplat++ as training inputs. Training and validation sets are split at the scene level, while final evaluation is performed on Replica~\cite{straub2019replica} and HSSD~\cite{khanna2024hssd}, which are not included in training. For IconNet, we use object-centric 3DGS from uCO3D~\cite{liu2025uco3d} for both training and evaluation, with train, validation, and test splits defined at the object level. 

Our training and quantitative evaluation primarily focus on indoor scenes, as many widely used public datasets for 3D scene reconstruction and understanding are indoor-centric~\cite{dai2017scannet,chang2017matterport3d,baruch2021arkitscenes,yeshwanth2023scannetpp}. In particular, Replica~\cite{straub2019replica} and HSSD~\cite{khanna2024hssd} provide reference geometry, allowing ground-truth images to be rendered from arbitrary novel camera poses and enabling direct evaluation of viewpoint-dependent 3DGS reconstruction quality. TraceNet is trained and evaluated on disjoint scene sets, and we assess its generalization on 27 held-out scenes with a total of 5,375 novel viewpoints. Using these scenes, we further evaluate the VUF through optimal view selection on 104 object instances with 48 candidate viewpoints per object and through camera trajectory generation on 27 scenes. These experiments demonstrate generalization across unseen indoor scenes, while generalization to outdoor environments is evaluated separately in the Appendix.

\subsubsection{Baselines and Metrics}

We compare against geometric viewpoint scoring~\cite{bordoloi2005view}, the image-based quality model MANIQA~\cite{yang2022maniqa}, the vision--language model SigLIP2~\cite{tschannen2025siglip2}, their combination SigLIP2+MANIQA, and the 3DGS camera optimization method SplaTraj~\cite{liu2024splatraj}. For TraceNet evaluation, we use CONVERGE~\cite{chen2026converge}, which estimates 3DGS uncertainty using training camera poses, as a strong reference baseline, together with a centroid baseline that assumes the scene center as the representative observation direction for each Gaussian. We also include an Oracle upper-bound reference that directly computes viewpoint reliability from ground-truth observation traces generated using the training camera poses. This allows us to evaluate TraceNet against a method with direct access to reconstruction-time observations, a simple geometric prior, and an idealized setting using ground-truth observation information. We additionally use random selection as a basic reference, and for camera trajectory generation, we compare against optimization using only the Path Prior.

TraceNet and reliability are evaluated using PLCC and SRCC with the actual novel-view PSNR, as well as Top-10\%, 25\%, and 50\% PSNR. For IconNet and the representativeness component of the VUF, we use GroundingDINO confidence~\cite{liu2024groundingdino}. Since GroundingDINO confidence reflects how clearly and distinctively the target object is represented from a given viewpoint, we use it as an independent semantic proxy for object representativeness and diagnostic visibility. Importantly, this metric is also distinct from SigLIP2~\cite{tschannen2025siglip2}, which is used as supervision for IconNet. IconNet is evaluated using PLCC, SRCC, and Top-$k$\% GroundingDINO scores, while optimal view selection is evaluated using Top-1 PSNR and GroundingDINO score. For camera trajectories, we report mean PSNR and GroundingDINO score, together with inference time and planning memory.

\subsubsection{Implementation Details}
Both TraceNet and IconNet use PTv3 as the backbone. TraceNet predicts observation traces over 64 directional bins from Gaussian attributes, while IconNet combines Gaussian attributes with shape-aware features extracted from GaussianMAE~\cite{ma2025shapesplat}. Both networks are trained using the AdamW optimizer. For the object-centric downstream experiments, the target specification is instantiated as a Gaussian subset $\mathcal{G}_t$. The formulation only assumes that the target Gaussian subset is specified, which can be provided manually or obtained using an object localization or segmentation method. In our experiments, we obtain $\mathcal{G}_t$ using the pretrained SceneSplat~\cite{li2025scenesplat} model and apply the same object-centered normalization used during IconNet training before representativeness field construction. SceneSplat semantic features are not used as inputs to TraceNet or IconNet, and TraceNet operates independently of the target specification. During VUF querying, the two components are combined using geometric fusion with equal weights ($\lambda=0.5)$.

For optimal view selection, all methods evaluate the same 48 candidate viewpoints around each target object. For camera trajectory generation, all methods use the same target ordering, initial camera, candidate goals, collision-aware planner, and trajectory constraints, while only the viewpoint scoring function is changed. Runtime measurements exclude model loading, object localization, candidate generation, and reference rendering for evaluation, while the RGB rendering time of image-based methods is included. Detailed settings and optimization protocols are provided in the Appendix.

\begin{figure*}[t!]
    \centering
    \includegraphics[width=1.0\linewidth]{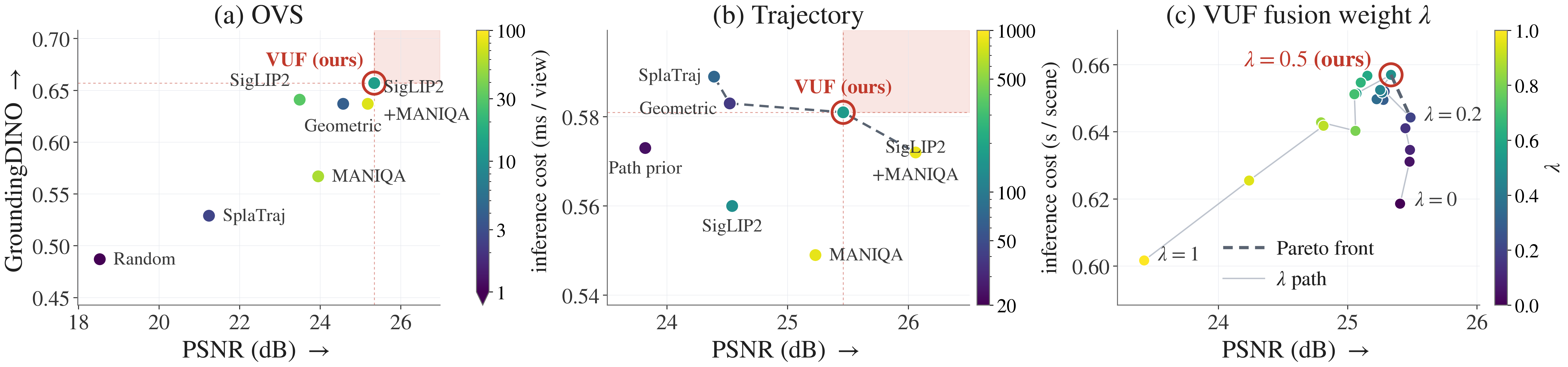}
    \caption{
Performance--efficiency trade-offs and VUF fusion-weight analysis.
(a) Optimal view selection (OVS), comparing PSNR and Grounding DINO score,
with color indicating inference time per view.
(b) Camera trajectory generation, comparing trajectory-level PSNR and
Grounding DINO score, with color indicating inference time per scene.
The shaded regions in (a) and (b) indicate viewpoints that would improve
upon VUF in both quality metrics; no baseline lies in these regions.
(c) Effect of the VUF fusion weight $\lambda$ on OVS performance.
The dashed curve denotes the Pareto front, while the solid curve traces
the performance variation as $\lambda$ changes.
}
\label{fig:pareto}
    \label{fig:pareto}
\end{figure*}

\begin{table}[t]
\centering
\caption{
Quantitative comparison for optimal view selection on Replica and HSSD. We report selected-view quality and evaluation efficiency. Time is reported in ms/view.
}
\label{tab:ovs}

\resizebox{\columnwidth}{!}{
\begin{tabular}{lccc}
\toprule
Method
& PSNR$\uparrow$\quad\quad\quad
& GDINO$\uparrow$\quad\quad\quad
& Time$\downarrow$ \\
\midrule

Random
& 18.53\quad\quad\quad
& 0.487\quad\quad\quad
& \textbf{0.001} \\

Geometric
& 24.57\quad\quad\quad
& 0.637\quad\quad\quad
& 3.96 \\

MANIQA
& 23.95\quad\quad\quad
& 0.567\quad\quad\quad
& 55.53 \\

SigLIP2
& 23.49\quad\quad\quad
& \underline{0.641}\quad\quad\quad
& 30.44 \\

SigLIP2+MANIQA\quad\quad\quad                     
& \underline{25.18}\quad\quad\quad
& 0.637\quad\quad\quad
& 78.70 \\

SplaTraj
& 21.24\quad\quad\quad
& 0.529\quad\quad\quad
& \underline{2.59} \\

\textbf{VUF (Ours)}
& \textbf{25.34}\quad\quad\quad
& \textbf{0.657}\quad\quad\quad
& 12.92 \\

\bottomrule
\end{tabular}
}
\end{table}

\subsection{Component Evaluation}
\subsubsection{View-dependent Reliability Estimation}
The left side of Table~\ref{tab:component_evaluation} reports the performance of TraceNet for view-dependent reliability estimation. TraceNet achieves higher PLCC and SRCC than Geometric, Centroid, and MANIQA, showing that the observation traces inferred solely from the optimized 3DGS, without reconstruction-time information, effectively reflect actual novel-view rendering quality. This indicates that the reliability predicted by TraceNet captures viewpoint-dependent variations in reconstruction quality. Although CONVERGE achieves the highest correlation by directly accessing the training camera poses, TraceNet remains competitive without such reconstruction-time information. In terms of Top-$k$ PSNR, TraceNet consistently identifies viewpoint subsets with high rendering quality and achieves the best performance at Top-10\%. TraceNet is also substantially faster to evaluate than the image-based quality model MANIQA, while maintaining efficiency comparable to geometric baselines. These results demonstrate that observation traces inferred from optimized Gaussian attributes provide an accurate and efficient estimate of view-dependent rendering reliability. Additional analysis of TraceNet generalization is provided in the Additional Experiments section of the Appendix.

\subsubsection{View-dependent Representativeness Estimation}
The right side of Table~\ref{tab:component_evaluation} reports the performance of IconNet for view-dependent representativeness estimation. IconNet consistently outperforms baselines such as Geometric, MANIQA, and SplaTraj in PLCC and SRCC with GroundingDINO while remaining competitive with SigLIP2, which is used as the teacher. In terms of Top-$k$ GroundingDINO score, IconNet also performs strongly overall, achieving the best results at Top-25\% and Top-50\%. Although SigLIP2+MANIQA achieves the highest score at Top-10\%, IconNet remains close in performance. In addition, IconNet requires substantially less evaluation time than image-based methods and also enables efficient inference compared with Geometric and SplaTraj. These results show that distilling image-space VLM priors into a Gaussian-level directional representation enables accurate and efficient estimation of object representativeness.

\begin{figure*}[ht!]
    \centering
    \includegraphics[width=\textwidth]{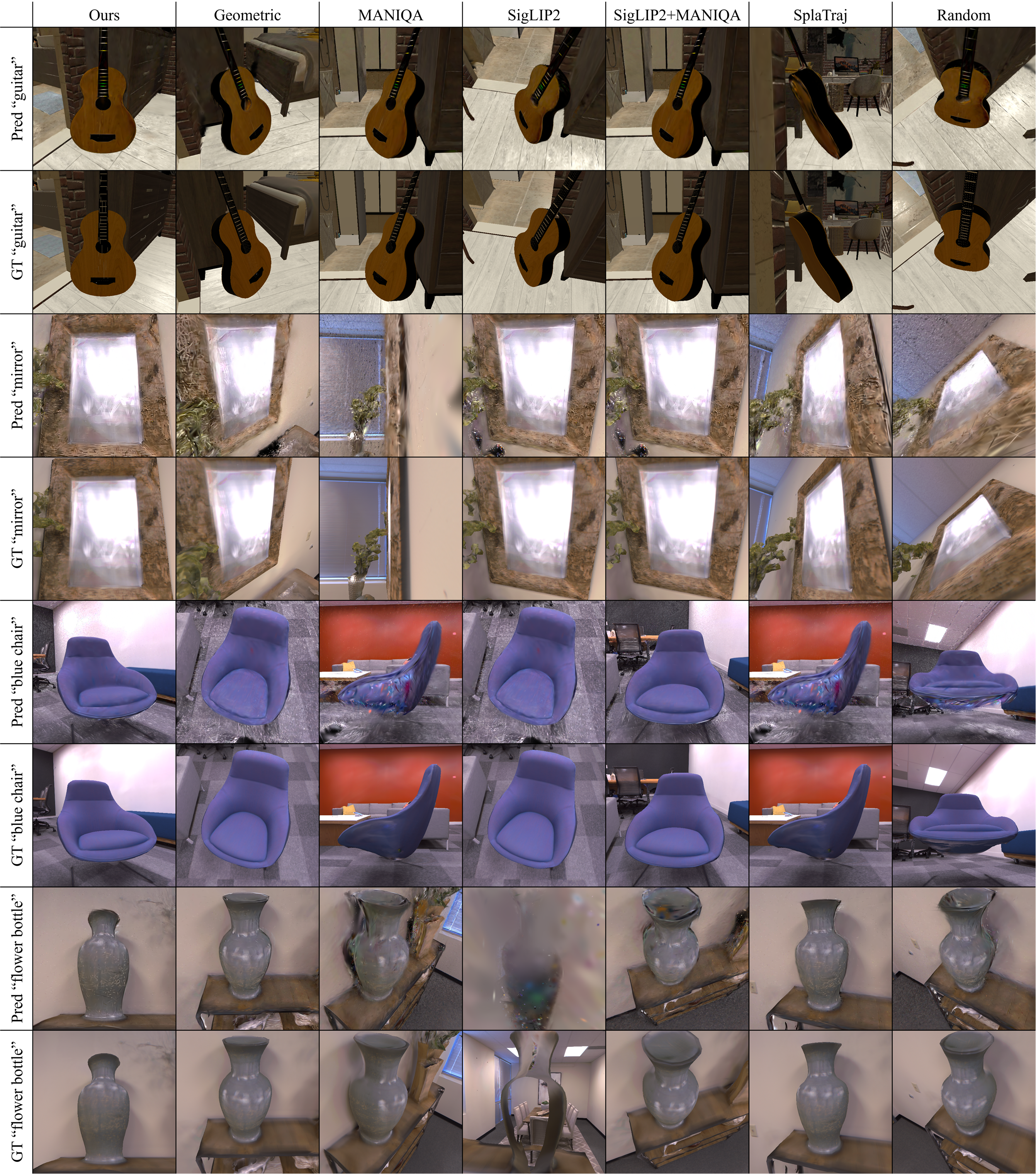}
    \caption{\textbf{Qualitative comparison of optimal view selection.} For each target object, we show the 3DGS rendering (Pred.) at the viewpoint selected by each method and the corresponding reference rendering (GT).}
    \label{fig:ovs}
\end{figure*}

\subsection{Optimal View Selection}
\subsubsection{Quantitative Evaluation}

Table~\ref{tab:ovs} compares optimal view selection using the VUF with existing geometric and image-based methods. VUF achieves the best performance in both PSNR and GroundingDINO score for the selected viewpoints. This shows that combining rendering reliability and object representativeness into a unified viewpoint utility is more effective for selecting viewpoints that are both reliable and representative than considering either factor independently. In contrast, existing methods tend to be biased toward specific criteria. The Geometric method achieves relatively high PSNR but a lower GroundingDINO score, whereas SigLIP2 shows strong object representativeness but relatively lower rendering quality. Combining SigLIP2 with MANIQA improves PSNR, but substantially increases inference cost. In comparison, VUF achieves higher performance on both quality metrics with lower viewpoint scoring time than image-based methods. This efficiency comes from repeatedly querying the fields constructed by TraceNet and IconNet, without requiring RGB rendering or image-based network evaluation.

Figure~\ref{fig:pareto}(a) further illustrates this performance--efficiency trade-off. VUF lies in the region with both high PSNR and high GroundingDINO score while maintaining lower inference cost than image-based methods. Figure~\ref{fig:pareto}(c) shows the effect of the fusion weight $\lambda$ used to combine reliability and representativeness. As $\lambda$ varies, a trade-off emerges between PSNR and GroundingDINO score, while $\lambda=0.5$ maintains strong performance on both metrics.

\subsubsection{Qualitative Evaluation}
Figure~\ref{fig:ovs} compares the 3DGS renderings (Pred) and reference renderings (GT) from the viewpoints selected by each method. Across diverse objects, VUF tends to select viewpoints that clearly reveal the target's characteristic shape while maintaining visual consistency between Pred and GT. In contrast, some baselines select viewpoints where the object is partially occluded, its characteristic shape is not sufficiently revealed, or reconstruction artifacts are prominent. These results visually demonstrate that VUF selects viewpoints that are both reliable and representative in real scenes.

\begin{figure*}[t!]
    \centering
    \includegraphics[width=\textwidth]{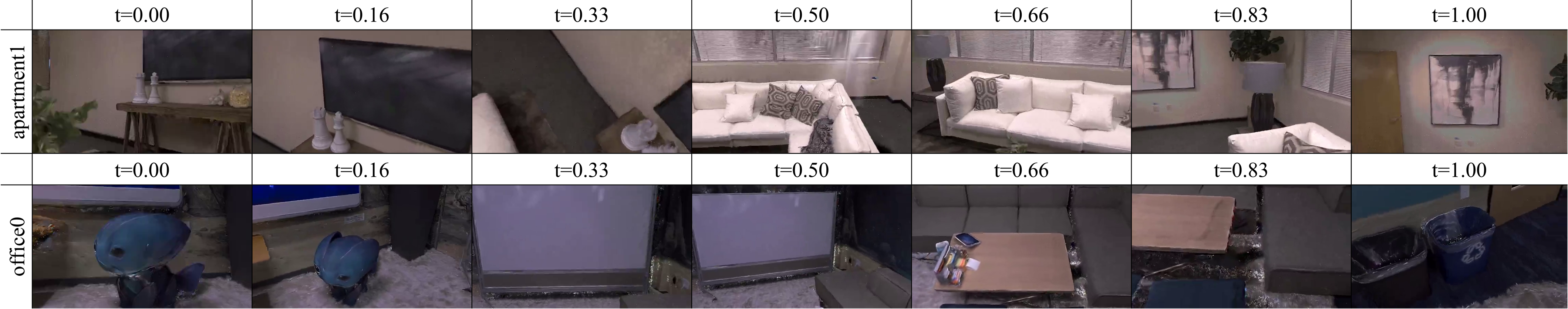}
    \caption{
Qualitative results of camera trajectory generation.
For each scene, we visualize uniformly sampled viewpoints along the generated trajectory.
In \textit{apartment1}, it transitions through
the chess piece, pillows, lamp, and photo frame, while in \textit{office0}, the trajectory sequentially observes the alien, whiteboard,
brown table, and trash can.
}
    \label{fig:traj}
\end{figure*}

\begin{figure}[t!]
    \centering
    \includegraphics[width=1.0\linewidth]{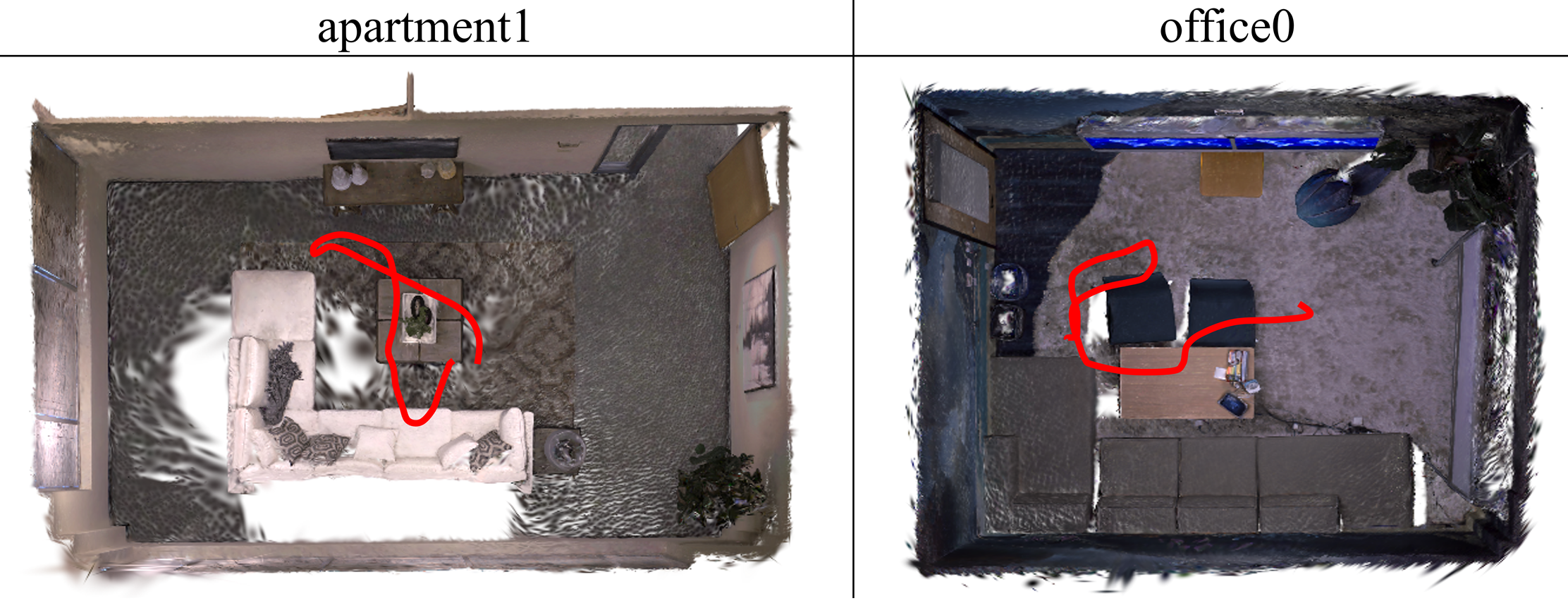}
    \caption{
Top-down visualization of camera trajectories in \textit{apartment1} and
\textit{office0}. Red arrows indicate the generated paths sequentially visiting
the specified target objects.
}
\label{fig:traj_top_down}
\end{figure}

\begin{table}[t]
\centering
\caption{
Quantitative comparison for camera trajectory generation on Replica and HSSD. We report trajectory quality and computational efficiency. Time is reported in s/scene.
}
\label{tab:trajectory}

\resizebox{\columnwidth}{!}{
\begin{tabular}{lcccc}
\toprule
Method
& PSNR$\uparrow$
& GDINO$\uparrow$
& Memory (MB)$\downarrow$
& Time$\downarrow$ \\
\midrule

Path Prior
& 23.82
& 0.573
& \textbf{412.18}
& \textbf{23.65} \\

Geometric
& 24.52
& \underline{0.583}
& \underline{418.87}
& \underline{38.80} \\

MANIQA
& 25.23
& 0.549
& 45,835.80
& 864.86 \\

SigLIP2
& 24.54
& 0.560
& 7,261.77
& 137.75 \\

SigLIP2+MANIQA
& \textbf{26.06}
& 0.572
& 47,346.04
& 898.35 \\

SplaTraj
& 24.39
& \textbf{0.589}
& 1,783.71
& 72.59 \\

\textbf{VUF (Ours)}
& \underline{25.46}
& 0.581
& 1,265.90
& 165.80 \\

\bottomrule
\end{tabular}
}
\end{table}

\subsection{Camera Trajectory Generation}
\subsubsection{Trajectory Quality}
Table~\ref{tab:trajectory} presents the results of applying VUF to camera trajectory generation. VUF achieves competitive performance in both mean PSNR and GroundingDINO score over the entire trajectory, maintaining both rendering quality and object representativeness without being biased toward a single metric. In particular, while SigLIP2+MANIQA achieves the highest PSNR and SplaTraj attains the highest GroundingDINO score, VUF maintains strong performance on both metrics, resulting in a more balanced trajectory quality.

Table~\ref{tab:cem} compares gradient-based optimization with the gradient-free Cross-Entropy Method (CEM)~\cite{rubinstein1999cem} to analyze the effect of the trajectory optimization strategy. VUF with CEM maintains trajectory quality comparable to gradient-based optimization while reducing planning memory from 1,265.90\,MB to 653.00\,MB and inference time from 165.80\,s/scene to 46.06\,s/scene. In addition, VUF-CEM achieves substantially lower memory cost than other CEM-based image methods while maintaining competitive trajectory quality and computation time. These results indicate that VUF is not tied to a specific differentiable optimizer and can also serve as an efficient viewpoint objective for gradient-free trajectory optimization.

Figure~\ref{fig:traj} and Figure~\ref{fig:traj_top_down} visualize trajectories generated using VUF at multiple time steps from the start to the end of the path. As the camera moves through different scenes, the target object and surrounding scene structure remain consistently visible, forming coherent visual sequences without abrupt degradation in rendering quality despite changes in viewpoint. This demonstrates that the learned viewpoint utility can serve not only to evaluate individual viewpoints but also as an objective for constructing an entire camera trajectory. Figure~\ref{fig:pareto}(b) further shows that VUF occupies a balanced position in the trade-off between PSNR and GroundingDINO score, confirming that this property is preserved in trajectory generation.

\begin{table}[t!]
\centering
\caption{
Comparison of gradient-based and CEM-based trajectory optimization.
Time is reported in s/scene.}
\label{tab:cem}

\resizebox{\columnwidth}{!}{
\begin{tabular}{lcccc}
\toprule
Method
& PSNR$\uparrow$
& GDINO$\uparrow$
& Memory (MB)$\downarrow$
& Time$\downarrow$ \\
\midrule

SigLIP2
& 24.54
& 0.560
& 7,261.77
& 137.75 \\

SigLIP2-CEM
& 24.24
& 0.562
& 1,659.65
& 48.57 \\

MANIQA
& 25.23
& 0.549
& 45,835.80
& 864.86 \\

MANIQA-CEM
& 25.90
& 0.562
& 17,802.90
& 196.92 \\

SigLIP2+MANIQA
& 26.06
& 0.572
& 47,346.04
& 898.35 \\

SigLIP2+MANIQA-CEM
& \textbf{26.20}
& \underline{0.576}
& 17,802.34
& 189.80 \\

VUF-Grad
& 25.46
& \textbf{0.581}
& \underline{1,265.90}
& 165.80 \\

\textbf{VUF-CEM}
& 25.60
& 0.570
& \textbf{653.00}
& \textbf{46.06} \\

\bottomrule
\end{tabular}
}
\end{table}

\subsubsection{Computational Efficiency}
Trajectory optimization repeatedly evaluates the objective over many camera poses, making computation and memory cost important considerations. As shown in Table~\ref{tab:trajectory}, VUF requires substantially lower planning memory and inference time than image-based methods such as MANIQA and SigLIP2+MANIQA, while also using far less memory than SigLIP2. This efficiency comes from querying the per-Gaussian fields through rasterization after the predictions of TraceNet and IconNet, without requiring an RGB image to be rendered and a separate 2D network to be executed for every candidate viewpoint. Therefore, for tasks such as trajectory optimization that involve repeated viewpoint evaluation, VUF provides practical computation and memory costs while maintaining visual quality.

\begin{figure*}[ht!]
    \centering
    \includegraphics[width=\textwidth]{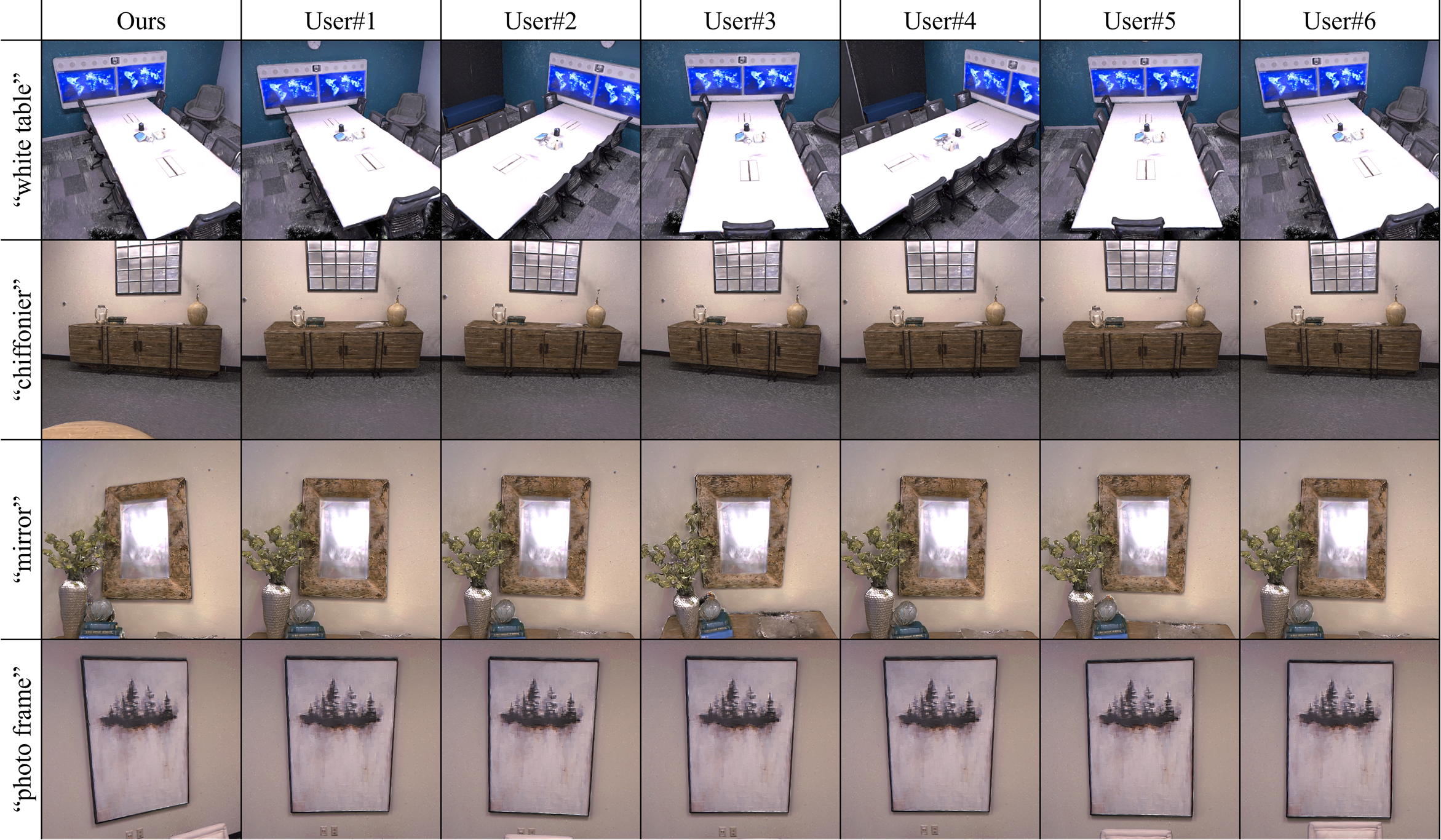}
    \caption{
Qualitative comparison with human-selected viewpoints.
For each target object, we show the viewpoint selected by VUF and
representative viewpoints selected by individual participants.
}
    \label{fig:human}
\end{figure*}

\begin{table}[t!]
\centering
\caption{
Comparison with human-selected viewpoints.
Human denotes inter-participant agreement.
}

\label{tab:human_eval}

\fontsize{7.5}{7.5}\selectfont
\begin{tabular*}{\columnwidth}{
@{\hspace{5pt}}
l
@{\extracolsep{\fill}}
ccc
@{\hspace{5pt}}
}
\toprule
Method
& Pose Dist.$\downarrow$
& Angle ($^\circ$)$\downarrow$
& Recall@30$^\circ$$\uparrow$ \\
\midrule

Random
& 3.683
& 90.50
& 0.083 \\

Geometric
& 1.895
& \underline{39.69}
& \underline{0.475} \\

MANIQA
& 1.966
& 46.64
& 0.339 \\

SigLIP2
& 1.833
& 40.80
& 0.409 \\

SigLIP2+MANIQA
& \underline{1.777}
& 40.21
& 0.377 \\

SplaTraj
& 2.668
& 63.81
& 0.177 \\

\textbf{VUF (Ours)}
& \textbf{1.067}
& \textbf{23.84}
& \textbf{0.743} \\

\midrule
\textit{Human}
& \textit{1.019}
& \textit{22.08}
& \textit{0.755} \\

\bottomrule
\end{tabular*}
\end{table}

\begin{table*}[t!]
\centering
\caption{
Ablation study of the reliability and representativeness components.
TraceNet primarily contributes to reconstruction quality, while IconNet
improves object representativeness.
}
\label{tab:ablation}

\fontsize{8.5}{8.0}\selectfont

\begin{tabular*}{\textwidth}{
@{\hspace{4pt}}
l
@{\extracolsep{\fill}}
ccccccc
@{\hspace{4pt}}
}
\toprule

&
\multicolumn{2}{c}{\textbf{OVS}}
&
\multicolumn{2}{c}{\textbf{Trajectory}}
&
\multicolumn{3}{c}{\textbf{Human Study}}
\\

\cmidrule(lr){2-3}
\cmidrule(lr){4-5}
\cmidrule(lr){6-8}

Variant
& PSNR$\uparrow$
& GDINO$\uparrow$
& PSNR$\uparrow$
& GDINO$\uparrow$
& Pose Dist.$\downarrow$
& Angle($^\circ$)$\downarrow$
& Recall@30$^\circ$$\uparrow$
\\
\midrule

IconNet only
& 23.43
& 0.602
& 24.03
& \underline{0.573}
& 3.365
& 79.37
& 0.127
\\

TraceNet only
& \textbf{25.41}
& \underline{0.619}
& 25.26
& 0.564
& \underline{1.237}
& \underline{28.33}
& \underline{0.600}
\\

\textbf{Full VUF}
& \underline{25.34}
& \textbf{0.657}
& \textbf{25.46}
& \textbf{0.581}
& \textbf{1.067}
& \textbf{23.84}
& \textbf{0.743}
\\

\bottomrule
\end{tabular*}
\end{table*}

\subsection{Human Evaluation}
To evaluate whether automatic metrics align with actual human viewpoint preferences, we conducted a user study. We selected 20 target objects from four Replica scenes, and 22 university students in their 20s and 30s participated in the experiment. The participants consisted of 13 males and 9 females with diverse academic backgrounds, including engineering, physical education, and fine arts. For each target object, participants were given the instruction, ``Select the optimal viewpoint by jointly considering object representativeness and rendering reliability.'' They were allowed to freely move the camera on a sphere defined around the target object and select their preferred viewpoint, resulting in a total of 440 responses. Each method evaluated the same 642 candidate poses on the sphere explored by the participants, and the viewpoint with the highest score was used as the prediction of that method. The study was reviewed and approved by the Yonsei University Institutional Review Board (IRB approval number: 7001988-202510-HR-2957-01)

Table~\ref{tab:human_eval} compares camera pose distance, angle difference, and Recall@30$^\circ$ between the prediction of each method and the human-selected viewpoint. Camera pose distance jointly measures the differences in camera position and orientation between two viewpoints, while angle difference denotes the angular difference between the two camera directions with respect to the target object. Recall@30$^\circ$ is the proportion of predictions whose angle difference is within 30$^\circ$. 

VUF achieves the lowest pose distance and angle difference among all automatic baselines, while also obtaining the highest agreement in Recall@30$^\circ$. This indicates that the viewpoints selected by VUF are better aligned with human viewpoint preferences than those selected by methods based on geometric, image-quality, or semantic criteria. The component ablation in Table~\ref{tab:ablation} further provides insight into this preference: TraceNet alone already shows substantially higher agreement with human selections than IconNet alone, suggesting that rendering reliability is the dominant factor in human viewpoint preference. Nevertheless, incorporating IconNet consistently improves all three human-study metrics, reducing pose distance from 1.237 to 1.067 and angle difference from 28.33$^\circ$ to 23.84$^\circ$, while increasing Recall@30$^\circ$ from 0.600 to 0.743. This demonstrates that object representativeness provides a meaningful complementary signal beyond rendering reliability and supports its role as a component of the proposed viewpoint utility. Figure~\ref{fig:human} qualitatively compares the viewpoint selected by VUF with the viewpoints chosen by individual participants. Across diverse target objects, VUF tends to select camera configurations similar to those preferred by human participants.

Statistical significance was assessed using one-sided Wilcoxon signed-rank tests on the paired errors between VUF and each baseline, with Holm correction applied for multiple comparisons. VUF yields significantly lower errors than all baselines in both pose distance and angle difference (all adjusted $p<10^{-15}$), and the significance is preserved when the analysis is aggregated at both the participant and object levels (all $p\leq0.018$).

The Human row in Table~\ref{tab:human_eval} represents inter-participant agreement, measured as the difference between viewpoints selected by different participants for the same target object. This serves as a reference showing that viewpoint preferences can vary across individuals even for the same object. Among all automatic methods, VUF achieves results closest to the Human row, indicating that the discrepancy between model predictions and human selections is most comparable to the natural variation in viewpoint preferences observed among participants. This further confirms that the viewpoint utility inferred by VUF effectively reflects human viewpoint preferences.

\begin{figure}[t!]
    \centering
    \includegraphics[width=\linewidth]{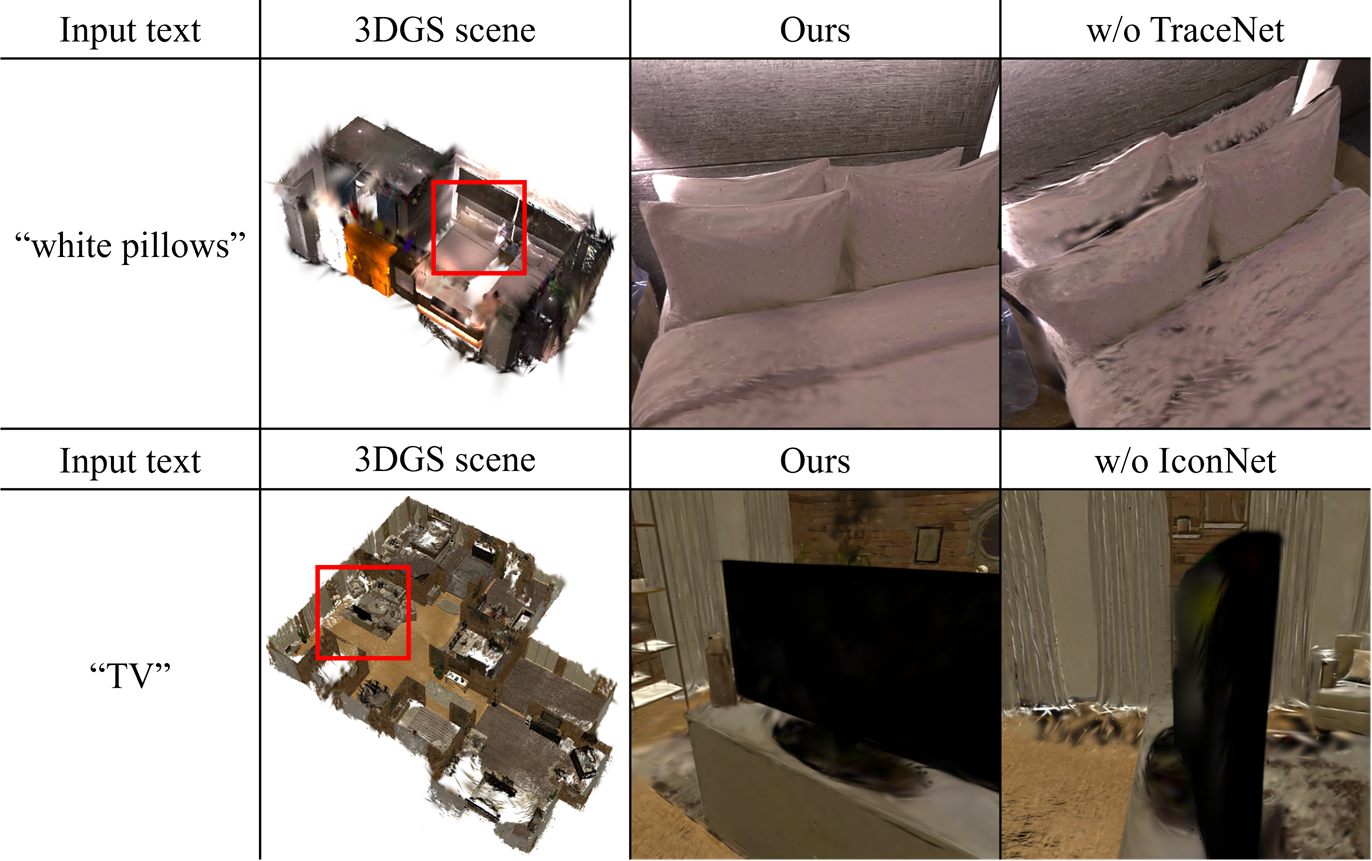}
    \caption{\textbf{Qualitative ablation study.} We compare the selected viewpoints after removing TraceNet or IconNet to illustrate the respective effects of reliability and representativeness.}
    \label{fig:ablation}
\end{figure}

\subsection{Ablation Study}
Table~\ref{tab:ablation} analyzes the contributions of TraceNet and IconNet to the final VUF. In optimal view selection, TraceNet only maintains high PSNR but yields a lower GroundingDINO score, while IconNet only captures representativeness but results in relatively lower rendering quality. The Full VUF, which combines both components, maintains high PSNR while achieving the highest GroundingDINO score, confirming an improved balance between reliability and representativeness. In camera trajectory generation, the Full VUF also outperforms both ablated variants in terms of both PSNR and GroundingDINO score, showing that the complementary roles of the two components are preserved in trajectory-level optimization.

Figure~\ref{fig:ablation} qualitatively illustrates these differences. Without TraceNet, the selected viewpoint may not sufficiently account for reconstruction reliability, whereas removing IconNet can lead to viewpoints that reveal the characteristic shape of the target object less effectively. These results confirm that TraceNet and IconNet respectively capture reliability and representativeness, and that combining the two is necessary to construct the final viewpoint utility.

We further ablate the two components of the observation trace predicted
by TraceNet. Using only the observation magnitude achieves a PLCC of
0.501 and an SRCC of 0.521, while using only the directional observation
distribution results in 0.376 and 0.368, respectively. Combining both
components improves performance to a PLCC of 0.526 and an SRCC of 0.544.
These results indicate that observation magnitude provides the primary
signal for rendering reliability, while directional observation
information provides complementary view-dependent cues.

\section{Conclusions and Limitations}

In this paper, we proposed Splat2View, which constructs a Viewpoint Utility Field (VUF) for a reconstructed 3D Gaussian Splatting (3DGS)~\cite{kerbl2023gaussians} scene by jointly modeling rendering reliability and object representativeness. TraceNet infers training-time observation traces from optimized Gaussian attributes, while IconNet distills VLM viewpoint preferences~\cite{tschannen2025siglip2} into directional Gaussian representations. This allows viewpoint utility to be estimated without access to reconstruction-time images or camera poses and subsequently queried without repeated RGB rendering or image-based model evaluation.

Experiments demonstrate that VUF provides a strong balance between rendering quality and object representativeness in optimal view selection and camera trajectory generation, while requiring substantially lower memory than image-based methods. Human evaluation further shows strong agreement between VUF and user-preferred viewpoints. These results demonstrate that Splat2View provides an effective viewpoint-aware representation for camera optimization in reconstructed 3DGS scenes.

Splat2View nevertheless has several limitations. First, the current model is trained and evaluated primarily on bounded indoor scenes, and its generalization to outdoor or large-scale unbounded environments remains limited. Future work will expand the training domain toward more diverse scene structures and scales. Second, the current formulation assumes static 3DGS and does not explicitly model temporal changes in geometry, visibility, or object configuration. Extending Splat2View to dynamic Gaussian representations could enable a spatio-temporal VUF that captures time-varying viewpoint utility. Finally, IconNet constructs target-specific representativeness from a specified Gaussian subset, making its prediction quality dependent on the accuracy of target localization. In our experiments, this subset is obtained using a pretrained object localization method; improvements in Gaussian-level localization and segmentation could therefore further improve the representativeness field and the resulting VUF.
\bibliographystyle{IEEEtran}
\bibliography{reference}

\begin{IEEEbiography}
[{\includegraphics[width=1in,height=1.25in,clip]{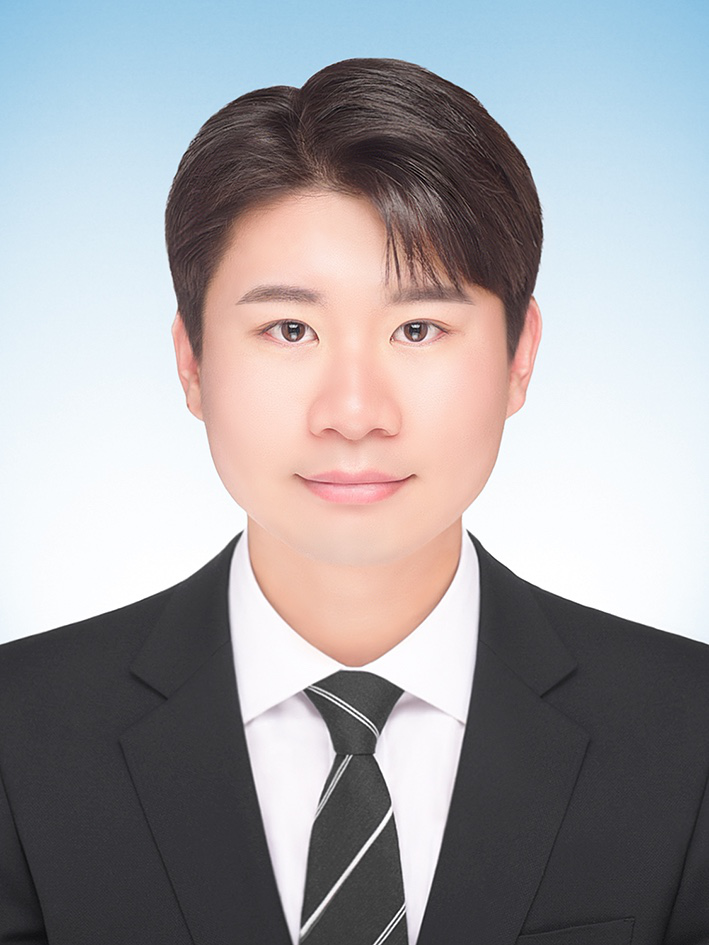}}]{Kyumin Kim} received the B.S. degrees in Information and Communication Engineering from Inha University, Incheon, South Korea, in 2025. He is currently working toward the M.S. degree in the Department of Intelligence Convergence at Yonsei University. His research interests include 3D vision, and computer graphics.
\end{IEEEbiography}

\begin{IEEEbiography}
[{\includegraphics[width=1in,height=1.25in,clip]{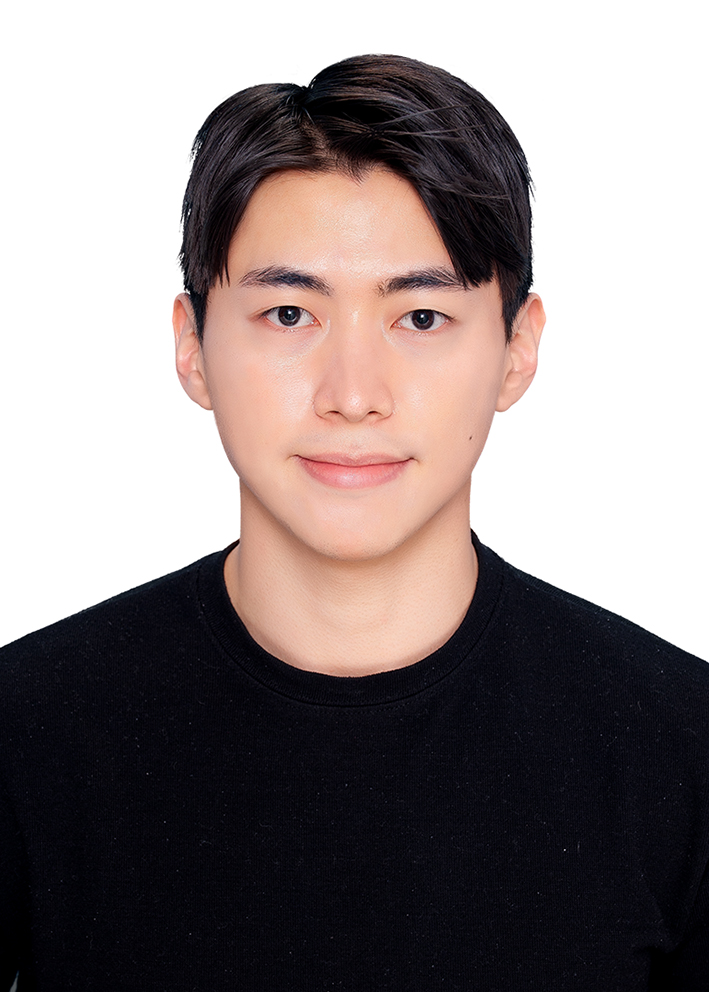}}]{Dohae Lee} received a dual B.S. degree in Food and Nutrition and Computer Science from Yonsei University (Seoul, South Korea) in 2019, and his Ph.D. degree in Computer Science from Yonsei University in 2025. He is currently the CEO of MeTown Inc. His research interests include 3D neural rendering and artificial intelligence.
\end{IEEEbiography}

\begin{IEEEbiography}
[{\includegraphics[width=1in,height=1.25in,clip]{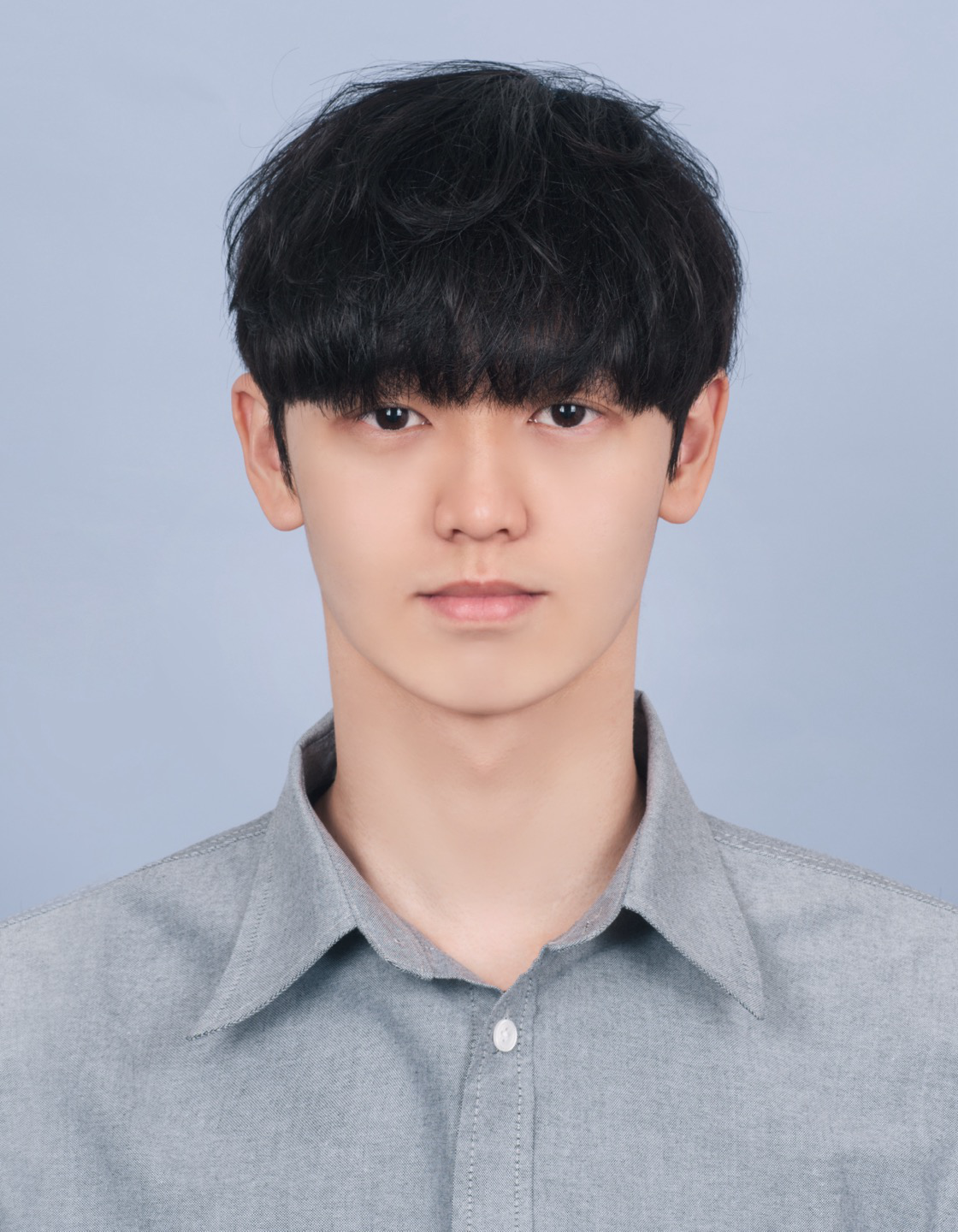}}]{Hanul Baek} received the B.S. degrees in Information and Communication Engineering from Dongguk University, Seoul, South Korea, in 2024. He is currently working toward the M.S. degree in the Department of Computer Science at Yonsei University. His research interests include 3D neural rendering, and computer graphics.
\end{IEEEbiography}

\begin{IEEEbiography}
[{\includegraphics[width=1in,height=1.25in,clip]{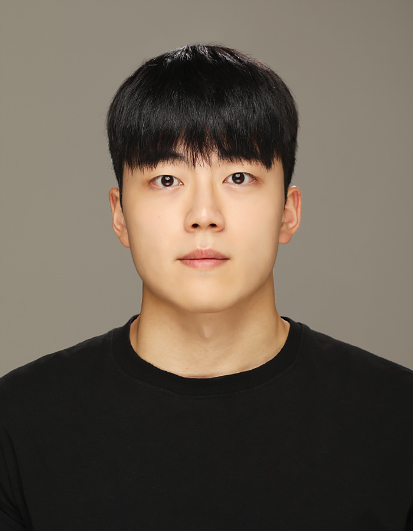}}]{Minseok Lee} received the B.S. degree in School of Software from Soongsil University, Seoul, South Korea, in 2026. He is currently working toward the M.S. degree in Computer Science at Yonsei University, Seoul, South Korea. His research interests include 3D vision and computer graphics.
\end{IEEEbiography}

\begin{IEEEbiography}
[{\includegraphics[width=1in,height=1.25in,clip]{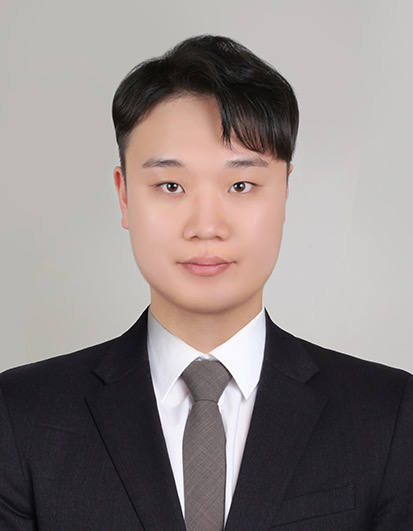}}]{Ho Jung Lee} received the B.S. degree in Computer Science from Yonsei University, Seoul, South Korea, in 2023. He is currently a Ph.D. student in the Integrated M.S.–Ph.D. program in the Department of Computer Science at Yonsei University. His research interests include virtual reality, human–computer interaction, and reinforcement learning.
\end{IEEEbiography}

\begin{IEEEbiography}
[{\includegraphics[width=1in,height=1.25in,clip]{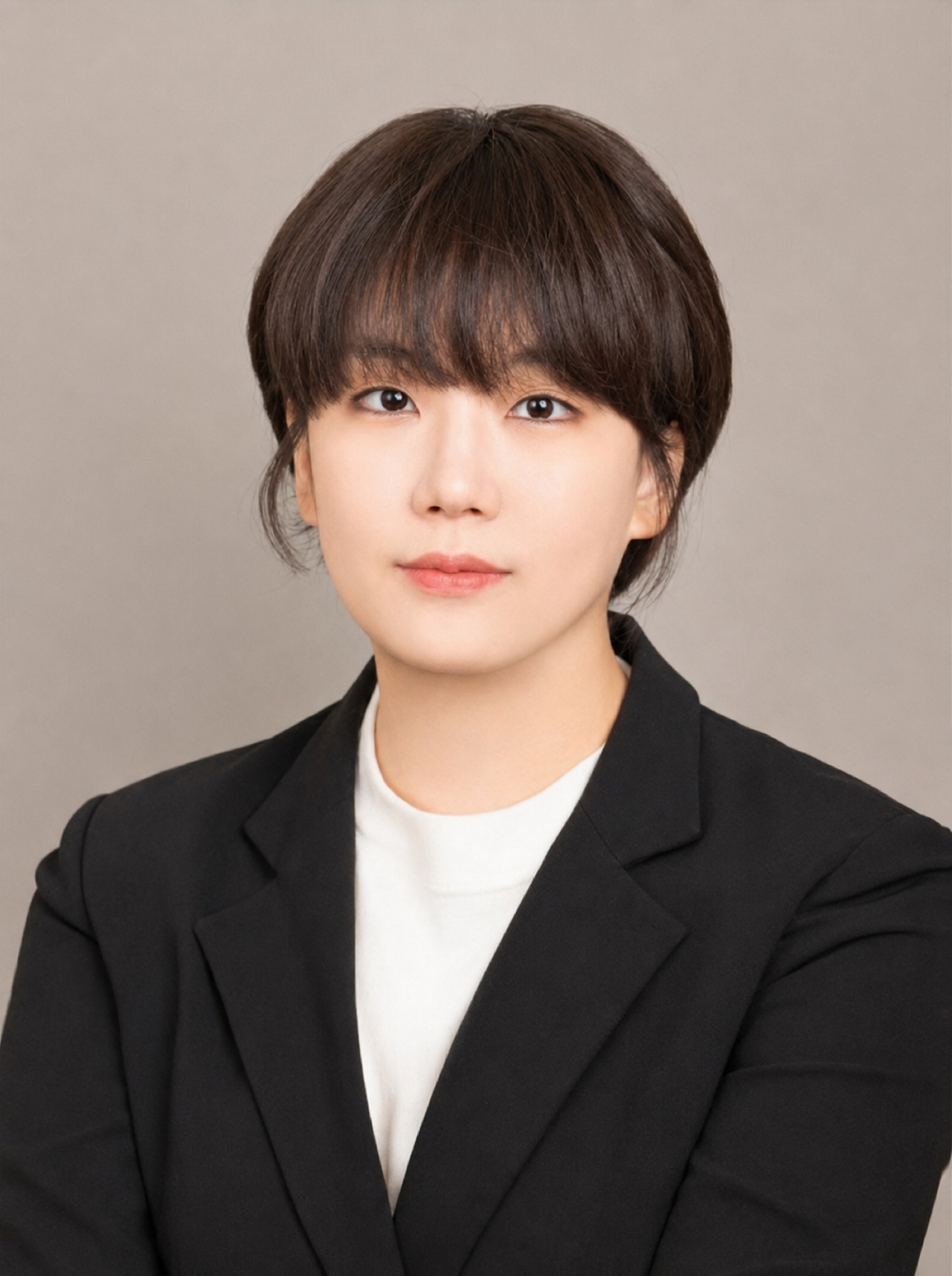}}]{Hayeon Kim} received the Ph.D. degree in computer science from Yonsei University, Seoul, South Korea. She is currently an Assistant Professor with the Department of Art \& Technology, Sogang University, Seoul, South Korea, where she leads the Experiential Reality Group. Her research interests include extended reality, adaptive interactive systems, human-computer interaction, and computer graphics.
\end{IEEEbiography}

\begin{IEEEbiography}
[{\includegraphics[width=1in,height=1.25in,clip]{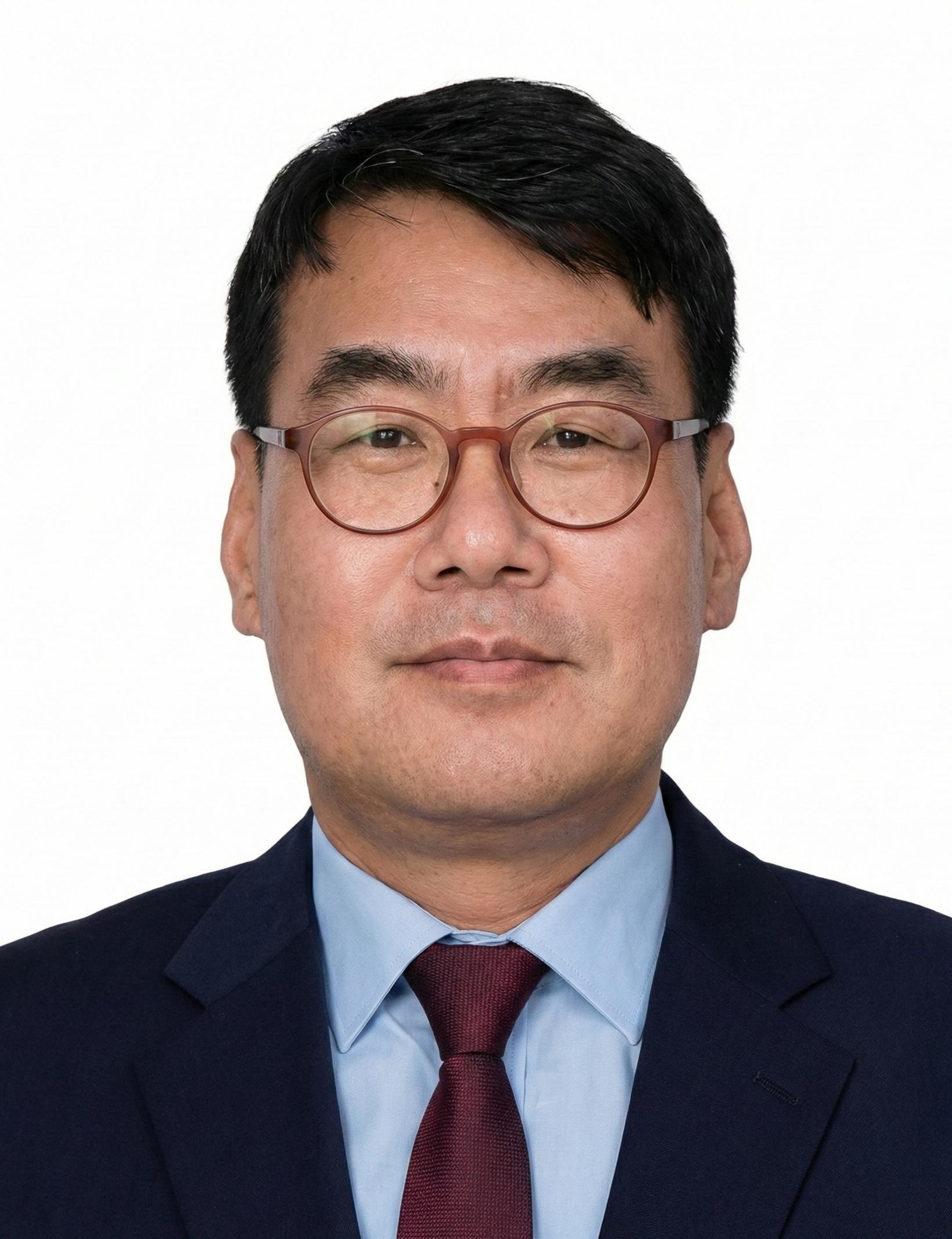}}]{In-Kwon Lee} received a B.S. degree in computer science from Yonsei University, Seoul, South Korea, in 1989, and the M.S. and Ph.D. degrees in computer science and engineering from Pohang University of Science and Technology, Pohang, South Korea, in 1992 and 1997, respectively. He is a Professor at the Department of Computer Science at Yonsei University. His research interests include computer graphics, human-computer interaction, and music technology.
\end{IEEEbiography}

\vfill

\end{document}


\title{Appendix}

\author{
Kyumin Kim\orcidlink{0009-0003-9808-9022},
Dohae Lee\orcidlink{0000-0003-4593-6614},
Hanul Baek\orcidlink{0009-0006-8154-1969},
Minseok Lee\orcidlink{0009-0009-5947-0203},
Ho Jung Lee\orcidlink{0009-0008-3122-8493},
Hayeon Kim\orcidlink{0000-0002-6529-0921},
and In-Kwon Lee\orcidlink{0000-0002-1534-1882}
}


\markboth{IEEE TRANSACTIONS ON VISUALIZATION AND COMPUTER GRAPHICS,~Vol.~XX, No.~XX, XXX~XXX}%
{Splat2View: Learning Viewpoint Utility Fields for 3D Gaussian Splatting}



\maketitle

\section{Additional Implementation Details}
\label{app:implementation}

\subsection{Observation Trace Construction}
\label{app:trace_construction}

To train TraceNet, we generate pseudo ground truth using the training camera poses employed for reconstruction. For Gaussian $g_i$ observed from camera $c_j$, the observation weight $w_{ij}$ is computed by normalizing the rasterized contribution of the Gaussian~\cite{kerbl2023gaussians} by its projected area:
\begin{equation}
w_{ij}
=
\frac{
\sum_{\mathbf{p}}
\alpha_{ij}(\mathbf{p})T_{ij}(\mathbf{p})
}{
\pi \max(r_{ij},1)^2
},
\end{equation}
here, $\alpha_{ij}(\mathbf{p})T_{ij}(\mathbf{p})$ denotes the alpha-blending contribution of Gaussian $g_i$ at pixel $\mathbf{p}$, and $r_{ij}$ is the projected radius computed by the rasterizer. We set $w_{ij}=0$ for Gaussians that are not projected onto the image. We then accumulate the observation weights over all training views and define the observation magnitude as
\begin{equation}
a_i =
\log\left(1+\sum_j w_{ij}\right).
\end{equation}
To construct the directional observation, we uniformly distribute $B=64$ bin centers $\{\mathbf{b}_k\}_{k=1}^{B}$ on the unit sphere using Fibonacci sampling. The viewing direction of each observation is computed as
\[
\mathbf{d}_{ij}
=
\frac{\mathbf{c}_j-\boldsymbol{\mu}_i}
{\|\mathbf{c}_j-\boldsymbol{\mu}_i\|},
\]
and is softly assigned to neighboring bins with the highest cosine similarity. Let $q_{ij,k}$ denote the corresponding assignment weight. The final directional distribution is defined as
\begin{equation}
p_{i,k}
=
\frac{\sum_j w_{ij}q_{ij,k}}
{\sum_j w_{ij}},
\qquad
\sum_{k=1}^{B}p_{i,k}=1.
\end{equation}
Thus, $a_i$ represents the overall observation magnitude of the Gaussian, while $\mathbf{p}_i$ represents its directional observation distribution. This camera information is used only to generate supervision, while TraceNet inference uses only the optimized 3DGS.

\subsection{Network Training Details}
\label{app}

The main training configurations of TraceNet and IconNet are summarized in Table~\ref{tab:training_details}. Both networks normalize Gaussian coordinates before input. TraceNet uses all Gaussians in the scene, while IconNet uses only the target Gaussian subset $\mathcal{G}_t$. For each input set, the coordinates are centered and divided by its spatial radius $s$, and the per-Gaussian scales are divided by the same factor, removing global translation and scale variation. Quaternion rotations and opacity are left unchanged, and color is represented only by the RGB-converted DC SH coefficient, so no SH rotation is required. This normalization is applied only to the network inputs; the predicted per-Gaussian quantities are associated back with the original Gaussians, and viewpoint scoring is performed in the metric world frame without normalizing the query camera. All transformations are computed directly from the 3DGS geometry and require neither reconstruction images nor camera poses.

For orientation, we align only the up vector with the canonical vertical axis and leave the azimuth unconstrained. Since the backbone is not rotation-equivariant, IconNet is trained with random yaw augmentation, while TraceNet uses eight-way yaw ensembling at inference. For each yaw, the predicted directional distribution is inverse-rotated to the original scene frame before averaging. IconNet additionally uses a frozen 384-D GaussianMAE~\cite{ma2025shapesplat} feature extracted from the target Gaussian subset. Both networks are trained on an NVIDIA H200 GPU.

\begin{table}[t!]
\centering
\caption{Training configurations of TraceNet and IconNet.}
\label{tab:training_details}

\resizebox{\columnwidth}{!}{
\begin{tabular}{lcc}
\toprule
Setting & TraceNet & IconNet \\
\midrule

PTv3 encoder channels
& $(80,120,160)$
& $(64,96,128)$ \\

PTv3 decoder channels
& $(80,120)$
& $(64,96)$ \\

PTv3 encoder depths
& $(1,2,1)$
& $(1,2,1)$ \\

PTv3 decoder depths
& $(1,1)$
& $(1,1)$ \\

PTv3 grid size
& 0.005
& 0.02 \\

GaussianMAE feature
& --
& 384-D, frozen \\

Directional representation
& 64 bins
& degree-2 SH \\

Training views / object
& --
& 48 \\

\midrule

Optimizer
& AdamW
& AdamW \\

Learning rate
& $1\times10^{-4}$
& $1\times10^{-4}$ \\

LR schedule
& cosine
& cosine \\

Weight decay
& 0.05
& 0.05 \\

Epochs
& 100
& 100 \\

Scene batch size
& 2
& 48 \\

Gradient clipping
& 1.0
& 1.0 \\

Dropout
& 0.2
& 0.2 \\

\midrule

$\lambda_{\mathrm{mag}}$
& 1.0
& -- \\

$\lambda_{\mathrm{dir}}$
& 0.5
& -- \\

$\lambda_{\mathrm{bin}}$
& 1.0
& -- \\

$\lambda_{\mathrm{reg}}$
& --
& 1.0 \\

$\lambda_{\mathrm{rank}}$
& --
& 0.1 \\

OT $\epsilon$
& 0.02
& -- \\

OT iterations
& 5
& -- \\

Ranking margin
& --
& 0.05 \\

\bottomrule
\end{tabular}
}
\end{table}

\begin{table}[t!]
\centering
\caption{
Configurations for camera trajectory optimization.
}
\label{tab:trajectory_details}

\resizebox{\columnwidth}{!}{
\begin{tabular}{lcc}
\toprule
Setting
& Gradient-based
& CEM \\
\midrule

Optimizer
& Adam
& CEM \\

Iterations
& 500
& 10 \\

Learning rate
& 0.002
& -- \\

Population size
& --
& 16 \\

Elite fraction
& --
& 0.25 \\

CEM smoothing
& --
& 0.5 \\

\midrule

$K$
& 8
& 8 \\

$N_{\mathrm{dir}}$
& 48
& 48 \\

$r$
& $\{0.85,1.0,1.15\}$
& $\{0.85,1.0,1.15\}$ \\

$N_{\mathrm{goal}}$
& 8
& 8 \\

FOV
& $60^\circ$
& $60^\circ$ \\

Utility norm.
& std.
& std. \\

\midrule

$\lambda_u$
& 5.0
& 5.0 \\

$\lambda_v$
& 10.0
& 10.0 \\

$\lambda_s$
& 5.0
& 5.0 \\

$\lambda_c$
& 100.0
& 100.0 \\

\bottomrule
\end{tabular}
}
\end{table}

\subsection{Baseline Implementations}
This section describes the implementation of the baselines used in our experiments.

\subsubsection{CONVERGE}
CONVERGE~\cite{chen2026converge} is used as a reliability baseline that leverages the camera poses used during reconstruction. It evaluates the quality of each candidate viewpoint based on reconstruction-time observation information. Therefore, unlike TraceNet, which uses only the optimized 3DGS, CONVERGE assumes access to reconstruction-time camera information at inference.

\subsubsection{Geometric}
The Geometric baseline adapts the volume-rendering-based viewpoint entropy of Bordoloi and Shen~\cite{bordoloi2005view} to 3DGS. While the original method evaluates viewpoint informativeness using voxel visibility, we replace voxels with Gaussian primitives and use each Gaussian's projected alpha-composited contribution as visibility. Viewpoints with higher entropy in this contribution distribution receive higher scores. For object-level evaluation, the same procedure is applied only to the target Gaussians.

\subsubsection{Centroid}
Centroid is a training-free reliability baseline. For each Gaussian, we define the direction toward the robust scene centroid as the reference direction and compute Gaussian-level reliability based on its alignment with the current viewing direction. These values are then aggregated into a viewpoint-level score using the same rasterization procedure as TraceNet.

\subsubsection{MANIQA}
MANIQA~\cite{yang2022maniqa} evaluates viewpoint quality by first rendering an RGB image from each candidate viewpoint and then applying the no-reference image quality assessment model MANIQA. In our experiments, we use the \texttt{maniqa-kadid} model and interpret higher MANIQA scores as higher viewpoint quality.

\begin{figure*}[ht!]
    \centering
    \includegraphics[width=1.0\linewidth]{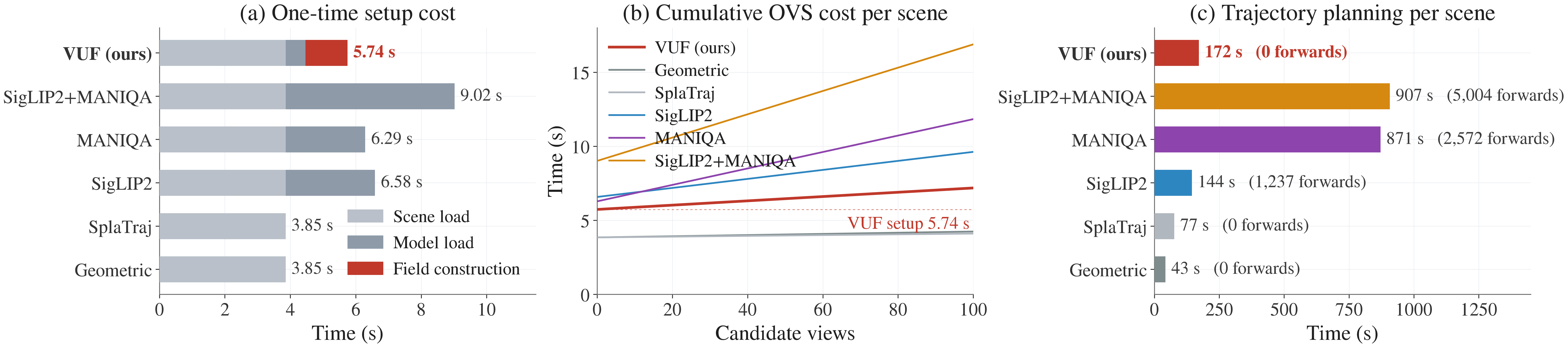}
    \caption{Computational cost analysis of VUF.
(a) Setup cost including scene loading, model loading, and field
construction. (b) Cumulative cost as the number of candidate viewpoints
increases during optimal view selection. (c) Per-scene trajectory planning
cost, with the number of 2D model forwards shown in parentheses.}
\label{fig:speed}
\end{figure*}

\subsubsection{SigLIP2}
SigLIP2~\cite{tschannen2025siglip2} renders an RGB image from each candidate viewpoint and computes the image--text similarity with a text prompt describing the target object. In our experiments, we use \texttt{google/siglip2-base-patch16-512} and interpret higher similarity as higher object representativeness.

\subsubsection{SigLIP2+MANIQA}
SigLIP2+MANIQA is a baseline that combines the object representativeness from SigLIP2 with the image quality from MANIQA. The two scores are individually normalized and then geometrically fused with equal weights to obtain the final viewpoint score.

\subsubsection{SplaTraj}
SplaTraj~\cite{liu2024splatraj} evaluates viewpoints using the projected mask of the target object. It employs an objective that encourages the target to remain close to the image center and occupy a predefined fraction of the image, for which we set the target area ratio to 0.2 in our experiments. The same target-centering and target-area objectives are used as the viewpoint scoring function in the trajectory experiments.

\subsubsection{Path Prior}
Path Prior is a baseline used only for camera trajectory generation. It does not use any learned or image-based viewpoint utility, and instead generates trajectories using only the framing, view alignment, smoothness, path, and collision constraints shared by all methods. It therefore represents the performance of the trajectory prior itself without any viewpoint utility.

\subsubsection{Random}
Random is a baseline that assigns a seeded random score to each candidate viewpoint. Candidate generation and the evaluation protocol are kept identical to those of the other methods, and it is used as a lower-bound reference for viewpoint selection.

\section{Downstream Task Protocols}
\label{app:downstream_protocols}

\subsection{Optimal View Selection}
\label{app:ovs_protocol}
For each target object, we construct a camera sphere centered at the object center and determine the camera distance such that the object is sufficiently contained within the view under a $60^\circ$ FOV. We uniformly sample 48 viewing directions on the sphere, and all methods evaluate the same candidate viewpoints. Let $S(v)$ denote the score assigned by each method. The final viewpoint is selected as
\begin{equation}
v^{*} = \arg\max_{v \in \mathcal{V}_{\mathrm{cand}}} S(v).
\end{equation}

\subsection{Camera Trajectory Generation}
\label{app:trajectory_protocol}

For camera trajectory generation, we fix the target visitation order and initial camera for each scene, and apply the same candidate generation, collision-aware planning, and trajectory constraints to all methods. Around each target, we generate candidate poses using 48 viewing directions and three radius scales $\{0.85,1.0,1.15\}$, and select the top 8 diverse candidates as goal candidates. We then sequentially connect the targets using a collision-free local planner to construct an initial trajectory. The initial trajectory is parameterized as a Catmull--Rom spline with 8 control points, and the camera positions and viewing directions are jointly optimized. For method $m$, the trajectory score is defined using its viewpoint scoring function $S_m$ as
\begin{equation}
\mathcal{L}_{\mathrm{score}}^{(m)}
=
\frac{1}{K}\sum_{k=1}^{K} S_m(v_k),
\end{equation}
where $v_k$ denotes the camera pose at the $k$-th trajectory control point, and $S_m$ is the viewpoint score used by each method, such as VUF, SigLIP2, or MANIQA. The final optimization objective is
\begin{equation}
\mathcal{L}_{\mathrm{traj}}^{(m)}
=
-\lambda_{u}\mathcal{L}_{\mathrm{score}}^{(m)}
+\lambda_{v}\mathcal{L}_{\mathrm{view}}
+\lambda_{s}\mathcal{L}_{\mathrm{smooth}}
+\lambda_{c}\mathcal{L}_{\mathrm{collision}} .
\end{equation}
$\mathcal{L}_{\mathrm{view}}$ encourages the target object to appear at an appropriate size in the image and the camera to face the object center, while $\mathcal{L}_{\mathrm{smooth}}$ suppresses abrupt changes in camera position and viewing direction. $\mathcal{L}_{\mathrm{collision}}$ prevents the camera from colliding with scene geometry or leaving the valid scene region. The same trajectory constraints and optimization settings are applied to all methods, and only the scoring function $S_m$ used to construct $\mathcal{L}_{\mathrm{score}}^{(m)}$ is changed across methods. The detailed optimization parameters are summarized in Table~\ref{tab:trajectory_details}.
 
\section{Additional Experiments}
\label{app:additional_experiments}

\subsection{Computational Cost Analysis}

We further analyze the computational cost of constructing and querying VUF.
Fig.~\ref{fig:speed}(a) compares the one-time setup cost, cumulative cost for optimal view
selection, and per-scene trajectory planning cost. The VUF setup requires
5.74~s, which is lower than the rendering-based baselines
(6.29--9.02~s).

As shown in Fig.~\ref{fig:speed}(b), VUF has a lower cumulative cost than the
rendering-based baselines from the first candidate view and becomes
increasingly advantageous as more viewpoints are evaluated. For trajectory
planning, Fig.~\ref{fig:speed}(c) shows that VUF requires no additional 2D model forwards
during optimization. Compared with SigLIP2+MANIQA, VUF reduces the total
per-scene cost from 907~s to 172~s while avoiding 5,004 2D forwards.
These results show that the field construction cost is effectively
amortized when the resulting VUF is repeatedly queried across viewpoints.

\subsection{Robustness to Reconstruction Quality}
\label{app}

We analyze the robustness of TraceNet to variations in 3DGS reconstruction quality. For 27 scenes from Replica~\cite{straub2019replica} and HSSD~\cite{khanna2024hssd}, we use the 1k, 3k, and 10k checkpoints saved from the same reconstruction run. All checkpoints share the same training camera trajectory and novel evaluation viewpoints, enabling a direct comparison of TraceNet performance across different reconstruction qualities. The results in Table~\ref{tab:reconstruction_quality} are averaged over the 27 scenes.

\begin{table}[t!]
\centering
\caption{
Robustness to different 3DGS reconstruction qualities.
}
\label{tab:reconstruction_quality}

\resizebox{\columnwidth}{!}{
\begin{tabular}{lcccc}
\toprule
Step
& Holdout PSNR
& Novel PSNR
& SRCC$\uparrow$
& Top-10\% PSNR$\uparrow$ \\
\midrule

1k
& 26.89
& 21.60
& 0.406
& 26.71 \\

3k
& 30.26
& 23.02
& 0.497
& 29.51 \\

10k
& 33.58
& 24.08
& 0.538
& 30.92 \\

\bottomrule
\end{tabular}
}
\end{table}

Table~\ref{tab:reconstruction_quality} shows that TraceNet's viewpoint-quality prediction performance improves as reconstruction quality increases. SRCC rises from 0.406 at the 1k checkpoint to 0.538 at 10k, while Top-10\% PSNR improves from 26.71\,dB to 30.92\,dB. Notably, TraceNet still maintains an SRCC of 0.406 even at the 1k checkpoint, where the reconstruction has not yet fully converged. These results show that TraceNet provides meaningful viewpoint-quality predictions across varying reconstruction qualities, with performance gradually improving as reconstruction quality increases.

\subsection{Robustness to Camera Trajectories}
\label{app}

We analyze the robustness of TraceNet to variations in the camera trajectories used for 3DGS reconstruction. For 27 scenes from Replica and HSSD, we reconstruct separate 3DGS models using different camera trajectories and apply the same TraceNet to each reconstruction.

The three variants represent different camera motion distributions. \textit{Walk} is a standard moving-camera capture obtained by uniformly sampling poses from the original camera trajectory. \textit{Forward-facing} uses the same camera positions as Walk, but restricts the viewing directions to a horizontal forward-facing orientation. \textit{In-place rotation} represents a capture setting with limited camera translation, where diverse viewing directions are observed from a restricted set of camera positions. All variants are evaluated on the same 200 novel viewpoints per scene, and the results in Table~\ref{tab:camera_trajectory} are averaged over the 27 scenes.

\begin{table}[t!]
\centering
\caption{
Robustness to camera trajectories used for 3DGS reconstruction.
}
\label{tab:camera_trajectory}

\resizebox{\columnwidth}{!}{
\begin{tabular}{lccc}
\toprule
Trajectory
& PLCC$\uparrow$
& SRCC$\uparrow$
& Top-10\% PSNR$\uparrow$ \\
\midrule

Walk
& 0.535
& 0.538
& 30.92 \\

Forward-facing
& 0.579
& 0.585
& 32.48 \\

In-place rotation
& 0.437
& 0.416
& 27.81 \\

\bottomrule
\end{tabular}
}
\end{table}

Table~\ref{tab:camera_trajectory} shows that TraceNet maintains consistent viewpoint-quality prediction performance across different capture trajectories. It achieves SRCC values of 0.538 and 0.585 for Walk and Forward-facing, respectively, and still maintains an SRCC of 0.416 under In-place rotation, where camera translation is highly restricted. These results indicate that TraceNet does not depend on a specific camera trajectory and can provide meaningful rendering quality predictions across diverse camera motion distributions.

\subsection{Robustness to different 3DGS Methods}
\label{app}

To examine whether TraceNet depends on a specific 3DGS reconstruction algorithm, we compare Vanilla 3DGS~\cite{kerbl2023gaussians} and 3DGS-MCMC~\cite{kheradmand2024mcmc} on 27 scenes from Replica and HSSD. Both methods reconstruct 3DGS models using the same 448 input views and are evaluated on the same 200 novel viewpoints per scene. The results in Table~\ref{tab:reconstruction_method} are averaged over the 27 scenes.

\begin{table}[t!]
\centering
\caption{
Generalization across different 3DGS reconstruction methods.
}
\label{tab:reconstruction_method}

\resizebox{\columnwidth}{!}{
\begin{tabular}{lcccc}
\toprule
Method
& Novel PSNR
& PLCC$\uparrow$
& SRCC$\uparrow$
& Top-10\% PSNR$\uparrow$ \\
\midrule

Vanilla 3DGS
& 24.28
& 0.493
& 0.500
& 30.66 \\

3DGS-MCMC
& 24.08
& 0.535
& 0.538
& 30.85 \\

\bottomrule
\end{tabular}
}
\end{table}

Table~\ref{tab:reconstruction_method} shows that TraceNet achieves similar viewpoint-quality prediction performance across different 3DGS reconstruction methods. It obtains SRCC values of 0.500 and 0.538 for Vanilla 3DGS and 3DGS-MCMC, respectively, while the corresponding Top-10\% PSNR values are also similar at 30.66\,dB and 30.85\,dB. These results indicate that TraceNet is not tied to the Gaussian representation produced by a specific reconstruction algorithm and can provide consistent viewpoint-quality predictions across different 3DGS reconstruction methods.

\subsection{Cross-Domain Transfer to Outdoor Scenes}
\label{app:outdoor}

\begin{table}[t!]
\centering
\caption{
Cross-domain transfer of Gaussian-level observation trace prediction.
}
\label{tab:outdoor}

\resizebox{\columnwidth}{!}{
\begin{tabular}{lccccc}
\toprule
Domain
& Mag. SRCC$\uparrow$
& Mag. PLCC$\uparrow$
& Mag. Log-MAE$\downarrow$
& Dir. Cos.$\uparrow$
& Dir. Top-5$\uparrow$ \\
\midrule

Indoor
& 0.722
& 0.619
& 0.095
& 0.914
& 73.4\% \\

Outdoor
& 0.348
& 0.195
& 0.254
& 0.260
& 15.6\% \\

\bottomrule
\end{tabular}
}
\end{table}

To further analyze the cross-domain transfer of TraceNet, we evaluate the model on both indoor and outdoor scenes from DL3DV~\cite{ling2024dl3dv}, neither of which is used during training. This comparison allows us to examine generalization within the same unseen dataset while contrasting indoor and outdoor scene settings. Since DL3DV does not provide corresponding ground-truth meshes, we directly evaluate Gaussian-level observation trace prediction. Specifically, SRCC, PLCC, and Log-MAE measure the accuracy of the predicted observation magnitude, while directional cosine similarity and Top-5 accuracy evaluate the directional observation distribution.

Table~\ref{tab:outdoor} shows a substantial difference between the two subsets. On unseen indoor scenes, TraceNet achieves an observation-magnitude SRCC of 0.722, PLCC of 0.619, and Log-MAE of 0.095, indicating strong transfer despite the dataset-domain shift. Directional observation prediction also generalizes well, achieving a cosine similarity of 0.914 and a Top-5 accuracy of 73.4\%. In contrast, performance decreases considerably on outdoor scenes: magnitude SRCC and PLCC drop to 0.348 and 0.195, respectively, while Log-MAE increases to 0.254. The degradation is substantially larger for directional observation prediction, where cosine similarity decreases to 0.260 and Top-5 accuracy to 15.6\%.

Importantly, both indoor and outdoor subsets come from the same unseen DL3DV dataset. Therefore, the substantially stronger performance on indoor scenes suggests that the degradation on outdoor scenes cannot be explained solely by dataset-level domain shift. Instead, the results indicate that observation-trace prediction, particularly its directional component, is sensitive to the difference between bounded indoor and unbounded outdoor settings. Observation magnitude exhibits greater robustness under this shift, whereas directional observation traces are more strongly affected. These results identify generalization to unbounded outdoor scenes as a primary limitation of the current TraceNet and motivate extending its training distribution to more diverse scene configurations.

\subsection{Fusion Strategy}
\label{app}

\begin{table}[t!]
\centering
\caption{Effects of different fusion strategies for VUF.}
\label{tab:fusion_strategy}

\resizebox{\columnwidth}{!}{
\begin{tabular}{lcccc}
\toprule
Fusion
& Top-1 PSNR$\uparrow$
& Top-1 GDINO$\uparrow$
& SRCC (PSNR)$\uparrow$
& SRCC (GDINO)$\uparrow$ \\
\midrule

Arithmetic
& 25.37
& 0.657
& 0.557
& 0.378 \\

Geometric
& 25.34
& 0.657
& 0.543
& 0.336 \\

Product
& 25.34
& 0.657
& 0.543
& 0.336 \\

Harmonic
& 25.19
& 0.658
& 0.528
& 0.320 \\

Min
& 25.10
& 0.649
& 0.519
& 0.313 \\

Max
& 23.66
& 0.621
& 0.517
& 0.358 \\

\bottomrule
\end{tabular}
}
\end{table}

We analyze the effect of the fusion operator used to combine reliability and representativeness in VUF. All experiments are conducted on 104 object instances from Replica and HSSD, with the component weight fixed at $\lambda=0.5$. Table~\ref{tab:fusion_strategy} reports the results of applying different fusion operators to the same component scores.

As shown in Table~\ref{tab:fusion_strategy}, arithmetic, geometric, harmonic, and minimum fusion achieve broadly similar performance. Compared with geometric fusion, arithmetic fusion differs by only $0.03$\,dB in Top-1 PSNR and $0.0003$ in Top-1 GDINO~\cite{liu2024groundingdino}, with no significant difference observed under paired bootstrap 95\% confidence intervals. Harmonic and minimum fusion likewise show no significant difference from geometric fusion. In contrast, maximum fusion performs significantly worse in both PSNR and GDINO.

In this work, we define VUF such that a viewpoint should have high utility only when both reliability and representativeness are high, and therefore adopt weighted geometric fusion based on this conjunctive interpretation. However, despite this theoretical motivation, the experiments do not reveal a meaningful performance difference among the mean-based fusion operators. This result indicates that VUF performance is not strongly dependent on a specific fusion operator.

\section{Human Evaluation Details}
\label{app:human_evaluation}

\subsection{Statistical Analysis}
\label{app:human_statistics}

To assess whether the differences between VUF and each baseline are statistically significant, we perform one-sided Wilcoxon signed-rank tests on 440 paired responses. Camera pose distance and angle difference are tested separately, with Holm correction applied for multiple comparisons against the six baselines for each metric. Effect size is measured using the matched-pairs rank-biserial correlation $r$, where larger positive values indicate that VUF is more consistently closer to the human-selected viewpoints.

\begin{table}[t!]
\centering
\caption{
Statistical comparison with human-selected viewpoints.
$p$-values are Holm-adjusted one-sided Wilcoxon tests.
}
\label{tab:human_statistics}

\resizebox{\columnwidth}{!}{
\begin{tabular}{lcccc}
\toprule
& \multicolumn{2}{c}{Pose Dist.}
& \multicolumn{2}{c}{Angle Diff.} \\
\cmidrule(lr){2-3}
\cmidrule(lr){4-5}

Baseline
& $r$
& $p$
& $r$
& $p$ \\
\midrule

SigLIP2+MANIQA
& 0.552
& 1.6e-23
& 0.565
& 1.5e-24 \\

SigLIP2
& 0.496
& 1.9e-19
& 0.473
& 8.5e-18 \\

Geometric
& 0.478
& 1.8e-18
& 0.439
& 7.2e-16 \\

MANIQA
& 0.723
& 2.9e-37
& 0.734
& 2.6e-38 \\

SplaTraj
& 0.803
& 6.8e-48
& 0.801
& 1.3e-47 \\

Random
& 0.994
& 2.0e-72
& 0.996
& 9.3e-73 \\

\bottomrule
\end{tabular}
}
\end{table}

Table~\ref{tab:human_statistics} shows that VUF achieves significantly lower camera pose distance and angle difference than all baselines, with all Holm-adjusted $p$-values below $10^{-15}$. The rank-biserial correlations range from 0.439 to 0.996, indicating that the advantage of VUF is consistent across individual responses.

To account for the repeated responses associated with the same participants and objects, we additionally aggregate the responses by participant ($n=22$) and by object ($n=20$), and repeat the same statistical tests. At the participant level, VUF achieves lower camera pose distance and angle difference than every baseline for all 22 participants ($p_{\mathrm{Holm}}=1.7\times10^{-6}$). At the object level, all comparisons also remain significant ($p_{\mathrm{Holm}}\leq0.018$). For the statistical tests, Random uses the results obtained with a fixed seed of 0 to enable paired comparisons.

\bibliographystyle{IEEEtran}
\bibliography{reference}

\vfill
